\documentclass[10pt]{article} 
\usepackage[accepted]{tmlr}

\usepackage{amsmath,amsfonts,bm}

\def\eqref#1{equation~\ref{#1}}

\def\1{\bm{1}}

\DeclareMathAlphabet{\mathsfit}{\encodingdefault}{\sfdefault}{m}{sl}
\SetMathAlphabet{\mathsfit}{bold}{\encodingdefault}{\sfdefault}{bx}{n}

\usepackage{hyperref}
\usepackage{url}
\usepackage{graphicx}
\usepackage{multirow}
\usepackage{amssymb}
\usepackage{xcolor}
\usepackage[table]{xcolor}
\usepackage{mathtools}
\usepackage{enumitem}
\usepackage[ruled,vlined]{algorithm2e}
\definecolor{lightblue}{HTML}{dbe2fd}
\definecolor{lightgray}{HTML}{F4F0EC}
\definecolor{revindigo}{HTML}{6d28d9}
\definecolor{revindigo2}{HTML}{CC5400}
\usepackage{enumitem}
\setlist{nosep}
\usepackage{booktabs}
\usepackage{makecell}

\usepackage{tikz}
\usetikzlibrary{arrows.meta,positioning,shapes.geometric}
\usepackage{wrapfig}

\usepackage{etoolbox}
\newrobustcmd{\roundX}{%
\begin{tikzpicture}[baseline=-0.7ex]
    \node[circle, fill=red, inner sep=0.1pt, minimum size=1.2ex] (char) {\vphantom{X}};
    \draw[white, line width=0.25ex, line cap=round] 
        (char.center) ++(-0.4ex,-0.4ex) -- ++(0.8ex,0.8ex)
        (char.center) ++(-0.4ex,0.4ex) -- ++(0.8ex,-0.8ex); 
\end{tikzpicture}%
}

\title{Improving Audio Grounding in Referring Audio-Visual \\Segmentation via Counterfactual Audio-Text Intervention}

\author{\name Jun-Chuan Chiew \email kyoyachuan.cs10@nycu.edu.tw \\
      \addr Department of Computer Science\\
      National Yang Ming Chiao Tung University, Taiwan
      \AND
      \name Ching-Chun Huang \email chingchun@nycu.edu.tw \\
      \addr Department of Computer Science\\
      National Yang Ming Chiao Tung University, Taiwan
      \AND
      \name Chien-Yi Wang \email chienyiwang0922@gmail.com\\
      \addr Amazon
      \AND
      \name Yi-Hsuan Tsai \email yhtsai@atmanity.io\\
      \addr Atmanity Inc.
      \AND
      \name Wei-Chen Chiu \email walon@cs.nctu.edu.tw \\
      \addr Department of Computer Science\\
      National Yang Ming Chiao Tung University, Taiwan}

\def\month{12}  
\def\year{2026} 
\def\openreview{\url{https://openreview.net/forum?id=J8039zf6Ym}} 

\begin{document}

\maketitle

\begin{abstract}
Referring Audio-Visual Segmentation (Ref-AVS) aims to segment object described by natural-language expressions in audio-visual scenes. A central challenge is \emph{audio grounding}: even when expressions require acoustic evidence (e.g., \textit{the loudest sounding object}), models may ignore audio by simply exploiting \emph{spurious visual-text correlations}. To mitigate shortcut learning in Ref-AVS, we propose \textbf{CATI}, a data-centric counterfactual augmentation pipeline that re-pairs acoustic states with matched expressions via \textbf{C}ounterfactual \textbf{A}udio-\textbf{T}ext \textbf{I}ntervention with three functional stages: isolating sound sources, intervening on acoustic attributes (e.g., volume), and recombining them with matched expressions to form counterfactual training samples. This process is designed to reduce reliance on spurious visual-text shortcuts by generating intervention-inspired training samples. To learn from the intervened data without sacrificing performance on standard tasks, we propose \textbf{MISA}, an audio-video MLLM-based segmentation framework. MISA aligns acoustic representations with language instructions, ensuring sensitivity to subtle acoustic cues in counterfactual scenarios while preserving robust multimodal behavior. To diagnose modality reliance, we introduce \textbf{C-Ref-AVSBench}, which splits test expressions into Audio-Centric, AV-Grounded, and Visual-Centric subsets. Experiments show that CATI and MISA consistently improve Audio-Centric performance, indicating more reliable use of the audio modality. Because a counterfactual pair requires several concurrent separable sources, the gains concentrate in the categories where such scenes are common, without degrading the other subsets. Project page: https://kyoyachuan.github.io/CATI/.
\end{abstract}

\section{Introduction}
\label{sec:intro}
\begin{figure}[!t]
    \centering
    \includegraphics[width=1.0\linewidth]{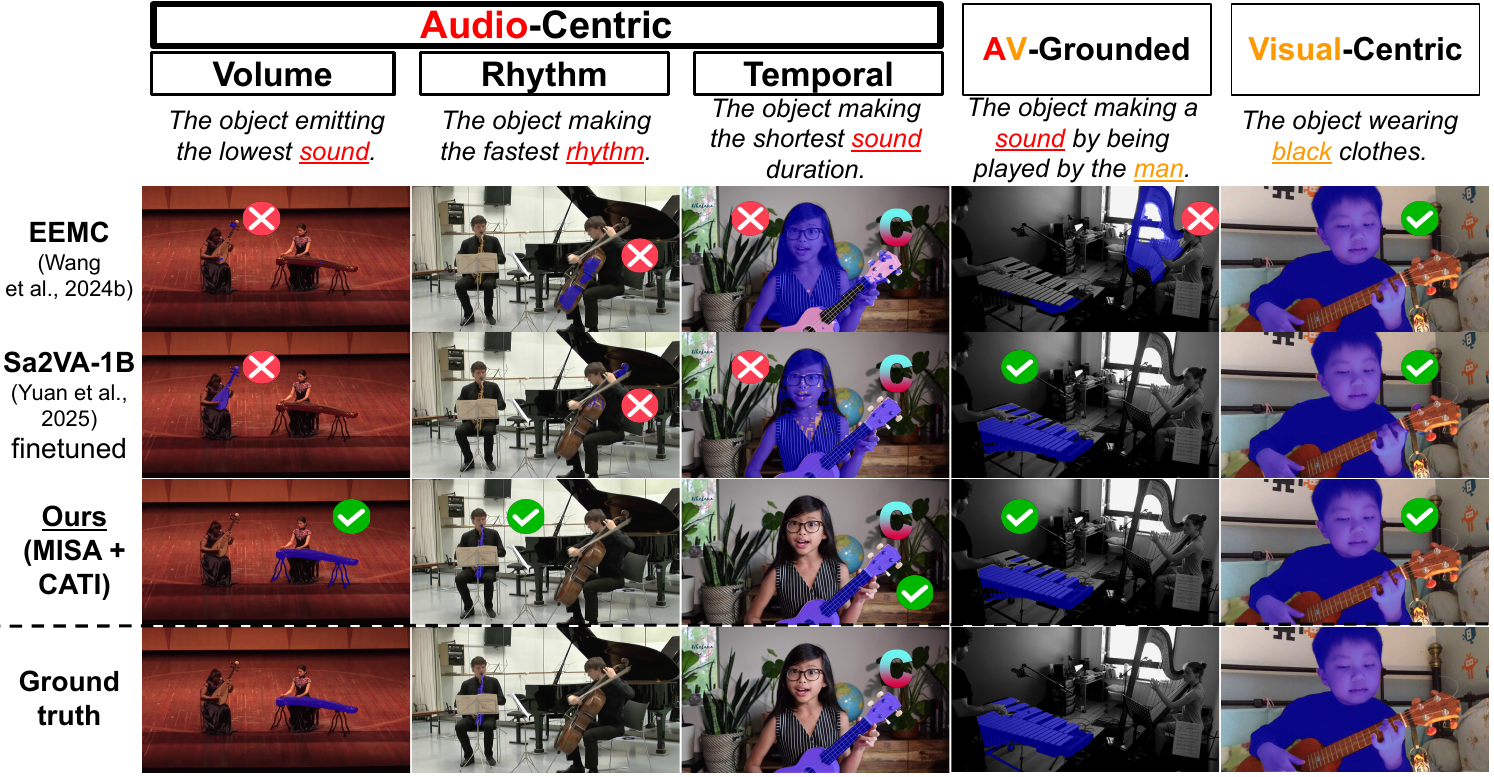}
    \caption{\textbf{Modality-specific scenarios for audio grounding.} Ref-AVS expressions may be {\color{red}Audio}-Centric (audio cues), {\color{orange}Visual}-Centric (visual cues), or {\color{red}A}{\color{orange}V}-Grounded (audio \& visual cues). Performance gaps on {\color{red}Audio}-Centric indicate the model's reliance on \emph{spurious visual-text shortcuts} and under-utilization of the audio cues, even when acoustic evidence is required for disambiguation. Notably, even a visual-text baseline (i.e., Sa2VA-1B) is competitive on {\color{red}A}{\color{orange}V}-Grounded queries, motivating modality-specific evaluation. In comparisons, our approach aims to improve audio grounding and audio-centric generalization.
    }
    \label{fig:introduction}
\end{figure}

\begin{figure}[!t]
    \centering
    \includegraphics[width=1.0\linewidth]{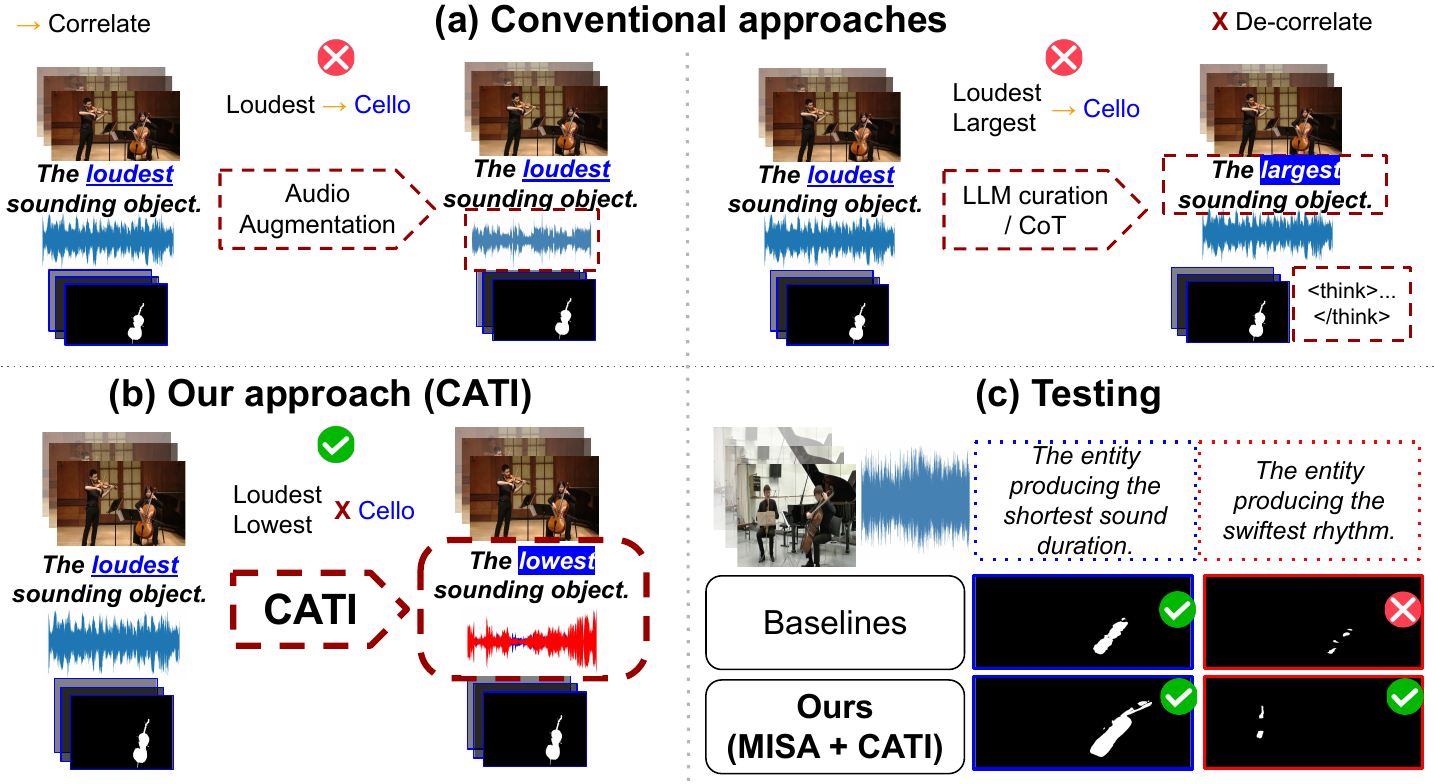}
    \caption{\textbf{Comparisons with conventional approaches.} In Ref-AVS, models can rely on \emph{spurious visual-text correlations} and ignore audio, even for Audio-Centric queries that require acoustic evidence. (a) Traditional data-centric methods, such as label-preserving audio augmentation or Chain of Thought (CoT), provide limited or unstable gains because they often keep the underlying acoustic-spatial correspondence fixed, failing to break the model's reliance on visual/text. (b) In contrast, \textbf{CATI} is a data-centric intervention that generates counterfactual audio mixtures and paired expressions under the same visual frames and mask supervision by manipulating and recomposing audio sources, increasing audio diversity and breaking these shortcuts. (c) This enriched supervision supports \textbf{MISA} in learning more reliable audio-grounded behaviors. (e.g., segmenting the ``{\color{red}saxophone}'' for ``{\color{red}The entity producing the swiftest rhythm.}'')}
    \label{fig:framework}
\end{figure}

Audio and visual information are essential in our daily lives. Humans can localize and attend to sound sources while parsing complex visual scenes, and can flexibly switch between cues (e.g., spatial layout vs. loudness) depending on the query. This capability motivates audio-visual perception systems that not only fuse modalities, but also \emph{use the correct modality} when required.

One relevant task is Referring Audio-Visual Segmentation (Ref-AVS)~\citep{wang2024refavs}, which aims to segment a target object in an audio-visual scene given a natural-language expression. Expressions span multiple scenarios, including Audio-Centric (audio cues), AV-Grounded (audio \& visual cues), and Visual-Centric (visual cues), requiring the model to decide which modality to leverage and how to fuse them (examples in Figure~\ref{fig:introduction}). While pioneering works~\citep{wang2024refavs,wang_sam2-love_2025,radman_tsam_2025,liu_auralsam2_2025} focus on multimodal transformer fusion with a segmentation model~\citep{cheng_masked-attention_2022,kirillov_segment_2023,ravi_sam_2024}, more recent methods incorporate Multimodal Large Language Models (MLLMs)~\citep{du_crab_2025,ying_towards_2025,zhou_think_2025,zhong_omni-r1_2025,luo_aurora_2025,jin_simtoken_2025,zhao_mar3_2026}. Despite promising progress, performance under each modality-specific scenario remains under-explored, and the model's reliance on audio is still unclear.

For instance, Figure~\ref{fig:introduction} highlights a consistent failure pattern: performance on Visual-Centric queries can be strong, while Audio-Centric queries are substantially harder. This gap exposes a fundamental shortcut learning issue: models often exploit spurious correlations between visual saliency and text, acting as a shortcut, to output visually plausible masks while ignoring the acoustic evidence required for accurate audio grounding. A key contributor is the \textbf{AV-Grounded} setting: many AV-Grounded expressions include explicit semantic cues (e.g., object names such as ``piano'' or ``saxophone'') that allow the target to be localized from vision and text alone, which can mask weak audio reasoning during both training and evaluation. Consistently, we observe that a strong MLLM-based segmentation baseline (Sa2VA-1B~\citep{yuan_sa2va_2025}) can appear competitive on AV-Grounded expressions even without audio input.

To improve audio grounding under such visual-text shortcut-prone conditions, we introduce \textbf{CATI}, a pipeline that leverages counterfactual augmentation to achieve stronger audio grounding. Unlike standard augmentations that preserve labels, CATI generates new audio-text-mask relationships within fixed visual scenes, creating an interventional training distribution. Concretely, given a video with multiple objects and their ground-truth masks, we (i) decompose audio into target/reference components, (ii) manipulate their acoustic states according to a sampled keyword (e.g., ``loudest''), and (iii) re-compose them into a counterfactual mixture paired with a templated expression. This creates training pairs where the \emph{correct mask must change with the audio} under the same visual scene, encouraging the model to use acoustic evidence for disambiguation instead of relying only on vision/text. For example, consider a video of a cello and a violin. If the original cello is loud, CATI distinguishes the sources and manipulates them, so the violin becomes the dominant sound. By pairing this new audio with the expression ``the loudest sounding object'' while keeping the visual frames and violin mask fixed, the model can no longer rely on visual-text shortcuts. Instead, it must ground its decision in the acoustic evidence to minimize training loss.

To effectively leverage the counterfactual supervision introduced by CATI, we build \textbf{MISA}, an audio-video MLLM-based segmentation model that integrates an audio encoder (MERT~\citep{li_mert_2023}) and aligns audio tokens with language via instruction-style training. Importantly, MISA is designed not only to strengthen audio grounding for Audio-Centric expressions, but also to maintain strong performance on AV-Grounded and Visual-Centric scenarios, avoiding a trade-off where improving audio sensitivity harms visual-text understanding. Together, MISA and CATI encourage our framework to rely on audio when expressions demand it in scenes with concurrent separable sources, while preserving robust multimodal behavior across scenarios.

Moreover, modality-specific evaluation is essential for diagnosing audio grounding: a single aggregate score can hide whether a model truly uses audio or simply follows visual-text shortcuts. Since the original Ref-AVSBench test set does not explicitly annotate which modality an expression requires, we introduce \textbf{C-Ref-AVSBench}, which categorizes expressions into Audio-Centric, AV-Grounded, and Visual-Centric subsets for targeted assessment of modality reliance.

In summary, our main contributions are as follows: (1) We introduce \textbf{CATI}, a data-centric counterfactual augmentation pipeline that improves audio grounding in multi-source scenes via Counterfactual Audio-Text Intervention under a fixed visual context; (2) We build MISA, an audio-conditioned instructed segmentation framework that integrates a dedicated audio encoder and aligns audio tokens with language; (3) We refine the benchmark as C-Ref-AVSBench to enable modality-specific diagnosis. By exposing how models exploit spurious visual-text shortcuts, we provide both the diagnostic insight and a robust counterfactual framework to ensure reliable multimodal reasoning. Figure~\ref{fig:framework} summarizes the proposed intervention and its role in improving audio grounding.

\section{Related Works}
\label{sec:related_works}
\paragraph{Referring Audio-Visual Segmentation.} Ref-AVS extends Referring Video Object Segmentation (RVOS)~\citep{ding_multimodal_2025} and Audio Visual Segmentation (AVS)~\citep{zhou_audiovisual_2022,zhou_audio-visual_2023} to mask objects guided by multimodal queries. Early methods like EEMC~\citep{wang2024refavs} employed transformers for fusion, while subsequent works integrated segmentation model variants~\citep{cheng_masked-attention_2022,kirillov_segment_2023,ravi_sam_2024,carion_sam_2026} to enhance segmentation capabilities~\citep{wang_sam2-love_2025,radman_tsam_2025,liu_auralsam2_2025,he_primed_2026}. Recently, the field has evolved to leverage the reasoning power of Multimodal Large Language Models (MLLMs)~\citep{lai_lisa_2024,yan_visa_2024,yuan_sa2va_2025,jin_simtoken_2025}. While most MLLMs traditionally focus on vision-language inputs~\citep{liu_visual_2023,chen_internvl_2024}, recent architectures incorporate audio and language reasoning for general audio-visual tasks~\citep{cheng_videollama_2024,xu_qwen25-omni_2025,leonardis_meerkat_2025}, as well as specialized Ref-AVS models such as OISA~\citep{ying_towards_2025} and Crab~\citep{du_crab_2025}. Reasoning-based methods like Omni-R1~\citep{zhong_omni-r1_2025}, TGS-Agent~\citep{zhou_think_2025} and AURORA~\citep{luo_aurora_2025} incorporate Chain of Thought (CoT)~\citep{wei_chain--thought_2022} for complex scene reasoning. These models typically use specialized encoders like BEATs~\citep{chen_beats_2023} or Whisper~\citep{radford_robust_2023} to tokenize signals, requiring large-scale alignment with text~\citep{kim_audiocaps_2019,chen_gigaspeech_2021}. On the evaluation side, R$^2$-AVSBench~\citep{zhou_think_2025} probes generalization with linguistically diverse, reasoning-intensive expressions, and OmniAVS~\citep{ying_towards_2025} evaluates omnimodal referring, where expressions combine text, speech, sound and image cues. Both make the expression harder, in its phrasing or its input modality, but neither splits expressions by the scene modality needed to resolve them, so neither can show whether a model actually uses audio. Indeed, Ref-AVS models may still under-utilize audio cues in scenarios where visual-text correlations are sufficient~\citep{zheng_mllms_2025}, a bottleneck that~\citet{selvakumar_audio-visual_2026} locates in multimodal fusion rather than in the audio encoder. Several responses to this observation have been proposed: PRIMED~\citep{he_primed_2026} rebalances the modalities architecturally, ACPO~\citep{baid_dont_2026} turns audio swapping into a preference objective for audio-visual question answering, and MAR3~\citep{zhao_mar3_2026} introduces a training-free multi-agent framework that diagnoses expression difficulty and modality dominance at inference time. We instead address shortcut learning from both the data and evaluation perspectives: rather than swapping whole audio tracks, we construct counterfactual audio-text pairs that re-order acoustic attributes among simultaneously audible sources, so that the target depends on the audio, and integrate a dedicated audio encoder~\citep{li_mert_2023}; for evaluation, we introduce C-Ref-AVSBench to diagnose audio grounding.

\paragraph{Counterfactual Intervention and Augmentation.}
Shortcut learning in multimodal tasks often stems from an over-reliance on unimodal priors~\citep{geirhos_shortcut_2020,agrawal_dont_2018}. Model-centric approaches such as debiasing branches~\citep{cadene_rubi_2019}, counterfactual reasoning~\citep{niu_counterfactual_2021},
interventional grounding~\citep{nan_interventional_2021} and implicit counterfactual learning~\citep{zha_implicit_2025} act on the model or its latent space rather than on the input it receives; in Ref-AVS, spurious visual-text correlations remain a powerful shortcut, allowing models to achieve competitive scores even without audio input, a bias also documented on the evaluation side by~\citet{li_audio-visual_2025} and~\citet{sun_unveiling_2024}. On the data side, standard audio augmentations~\citep{wang_comprehensive_2025,sapru_using_2022}, synthetic matching strategies~\citep{liu_annotation-free_2024} and theoretical analyses of outcome-invariant data augmentation~\citep{akbar2025symmetryAsIntervention} diversify the training distribution while keeping the target outcome invariant, and such label-preserving transformations leave the static co-occurrence between visual objects and referring expressions intact; the same holds for the human-verified rephrased split of~\citet{ma_look_2025} in audio-visual question answering, which varies the question while preserving the answer. Outcome-changing augmentation instead switches
the label: Counterfactual Data Augmentation~\citep{kaushik_learning_2020} and Counterfactual Samples Synthesizing~\citep{chen_counterfactual_2020,chen_counterfactual_2023} mask or delete inputs and reassign the target, while VPO~\citep{chen_unraveling_2024} decorrelates audio from visual bias by pairing objects with class-matched audio from other videos. We extend this outcome-changing paradigm to Ref-AVS with CATI, which removes no source but re-orders a relational acoustic attribute among sources that remain simultaneously audible, modifying acoustic states and paired expressions jointly to switch the ground-truth target mask under a fixed visual scene and increase the conditional mutual information between the audio signal and the target mask given vision and text.

\section{Proposed Method}
\label{sec:proposed_method}
\subsection{Counterfactual Learning Formulation}

Ref-AVS aims to predict the target segmentation mask $M$ conditioned on the visual frames $V$, acoustic signal $S$, and referring expression $E$, i.e., $P(M \mid V, S, E)$. Here $M = \{m_1, \dots, m_K\}$ is the per-frame mask sequence of the single object referred to by $E$, and $d^{(m)}$ denotes its value in a given sample $d$. Although this objective is multimodal, observational training data $D$ often exhibits strong co-occurrences between visual appearance $V$ and textual descriptions $E$ (e.g., explicit object categories or single salient foreground objects). Consequently, the conditional mutual information between the target mask and the acoustic signal given vision and text,

\begin{equation}
    \label{eq:mutual_information}
    I_D(M; S \mid V, E) = H_D(M \mid V, E) - H_D(M \mid V, E, S),
\end{equation}

is small: its per-condition terms $I_D(M; S \mid V\!=\!v, E\!=\!e)$ are near zero for a large fraction of the $(v, e)$ pairs in $D$, allowing models to approximate $P_D(M \mid V, S, E) \approx P_D(M \mid V, E)$ and produce plausible masks while under-utilizing the acoustic signal $S$.

To mitigate this visual-text shortcut reliance, we construct counterfactual training examples $\tilde{D}$ that explicitly raise $I(M;S \mid V,E)$. Figure~\ref{fig:framework} illustrates this contrast. Unlike conventional label-preserving augmentations that keep both the visual scene $V$ and the target mask $M$ fixed, CATI holds the visual context $V$ invariant while synthesizing manipulated audio mixtures $\tilde{s}$ and matched referring expressions $e$ that correspond to different target objects $M$ within the same video. Because the counterfactual samples of a video are generated over its annotated objects in turn, the same visual frames $V$ and the same expression template $e$ (e.g., ``the loudest sounding object'') occur with different ground-truth masks $M$ depending on the acoustic
state $\tilde{s}$. Vision and text alone therefore leave the target uncertain, $H(M \mid V\!=\!v, E\!=\!e) > 0$, while the audio resolves it; the corresponding per-condition terms are strictly positive, and since a conditional mutual information is an expectation of non-negative terms, $I_{D \cup \tilde{D}}(M; S \mid V, E) > 0$. We optimize our model over the joint distribution of the observational dataset $D$ and the counterfactual dataset $\tilde{D}$:

\begin{equation}
    \label{eq:objective}
\mathcal{L} = \mathbb{E}_{(V, S, E, M) \sim D \cup \tilde{D}} [\mathcal{L}_{\text{instruction}}].
\end{equation}

A positive $I(M; S \mid V, E)$ makes the acoustic signal informative in the training distribution; Section~\ref{ref:audio_ablations} measures whether a model trained with Eq.~\ref{eq:objective} relies on it.

\subsection{CATI: Counterfactual Audio-Text Intervention}

\begin{figure}[!t]
    \centering
    \includegraphics[width=1.0\linewidth]{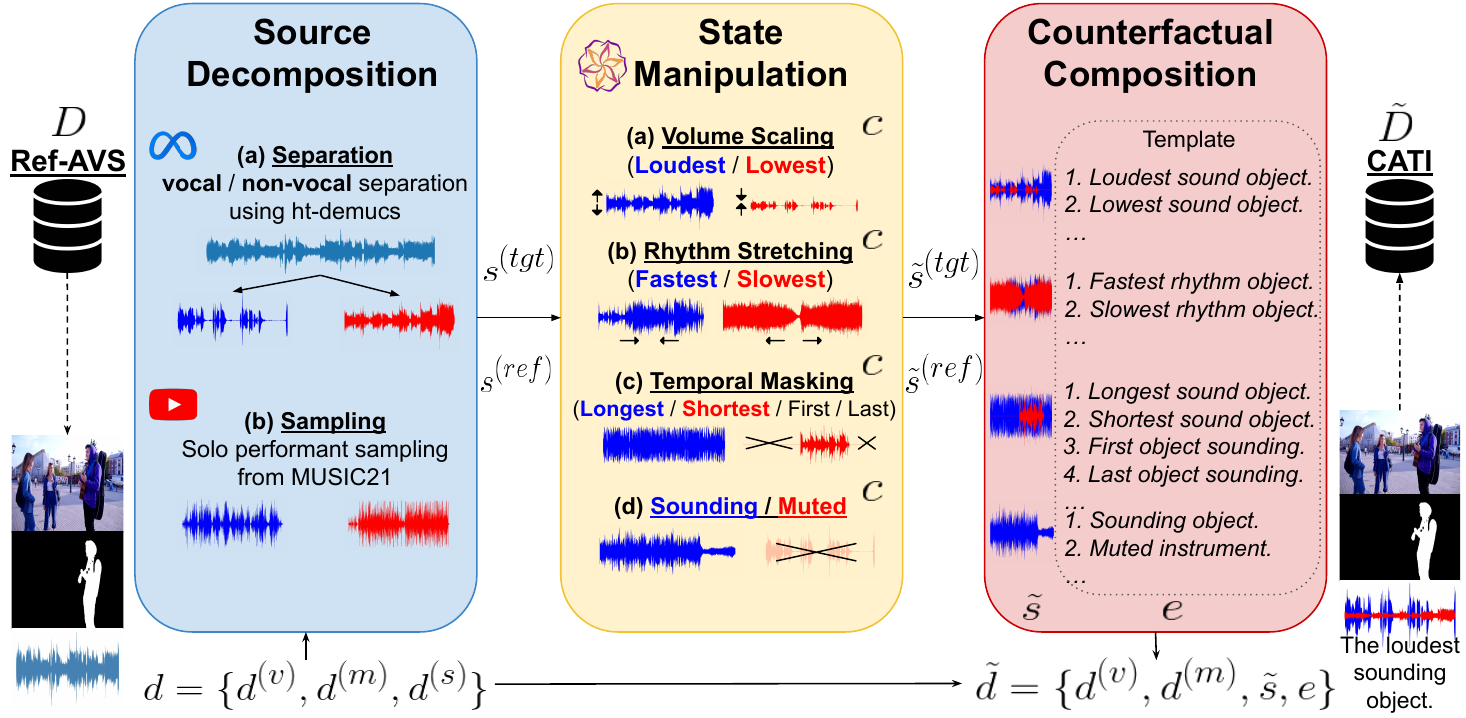}
    \caption{\textbf{CATI.} Given the Ref-AVS dataset $D$, we manipulate the audio modality and sample a matched expression to form a counterfactual dataset $\tilde{D}$. We sample $d = \{d^{(v)}, d^{(m)}, d^{(s)}\} \in D$. We first perform \textbf{Source Decomposition} to obtain target $s^{(tgt)}$ and reference $s^{(ref)}$ signals via Separation or Sampling. Next, we apply \textbf{State Manipulation} to obtain counterfactual signals $\tilde{s}^{(tgt)}$ and $\tilde{s}^{(ref)}$ using audio transformations conditioned on a causal keyword $c$. Finally, we perform \textbf{Counterfactual Composition} by mixing the signals into $\tilde{s}$ and sampling an expression $e$ from templates. This creates a counterfactual sample $\tilde{d} = \{d^{(v)}, d^{(m)}, \tilde{s}, e\}$ in which the target mask $M$ is determined by the audio-text relationship rather than by visual cues that are invariant to the audio.}
    \label{fig:augmentation}
\end{figure}

This section introduces \textbf{CATI}, a Counterfactual Audio-Text Intervention pipeline that constructs counterfactual audio-text samples to increase $I(M; S | V, E)$ under a fixed visual scene. CATI consists of three stages: \textbf{Source Decomposition}, \textbf{State Manipulation}, and \textbf{Counterfactual Composition}, to physically generate the interventional samples $\tilde{D}$ required to break shortcut reliance during training. Figure~\ref{fig:augmentation} illustrates the overall pipeline.

\paragraph{Source Decomposition.} We obtain target and reference audio signals guided by the video and its category annotation. Given a sample $d = \{d^{(v)}, d^{(m)}, d^{(s)}\} \in D$ (visual frames, ground-truth mask sequence, and audio), we randomly sample an expression keyword $c$, assign the annotated category of the referred object as the target $c^{(tgt)}$, and assign another category present in the same video as the reference $c^{(ref)}$. We then choose one of the following operations to obtain the target and reference signals, denoted as $s^{(tgt)}$ and $s^{(ref)}$:

\begin{enumerate}[label=(\alph*)]
    \item \textbf{Separation}: In the vocal and non-vocal scenes, we augment the existing audio source $d^{(s)}$ by separating it into vocal and non-vocal signals, denoted as $s^{(voc)}$ and $s^{(nov)}$, by leveraging ht-demucs~\citep{rouard_hybrid_2022}, which is a hybrid spectrogram transformer model for music source separation, with advantages in the separation of vocal and non-vocal. We then assign signals according to $c^{(tgt)}$ and $c^{(ref)}$ as follows:
    \begin{equation}
        \label{eq:vocal}
        s^{(tgt)}, s^{(ref)} = \begin{cases*}
            s^{(voc)}, s^{(nov)}, & if $c^{(tgt)}$ corresponds to $s^{(voc)}$, \\
            s^{(nov)}, s^{(voc)}, & if $c^{(tgt)}$ corresponds to $s^{(nov)}$.
        \end{cases*}
    \end{equation}
    \item \textbf{Sampling}: While separating mixture audio source of multiple instruments is non-trivial, we sample audio signals from an extra dataset, MUSIC21~\citep{zhao_sound_2019} denoted as $D_{M}$, which is an audio-visual source separation dataset consisting of various solo performance videos, given the category condition $c^{(tgt)}, c^{(ref)}$, to enhance the audio variation: $s^{(tgt)} \sim D_{M} | c^{(tgt)}, s^{(ref)} \sim D_{M} | c^{(ref)}$.
\end{enumerate}

\paragraph{State Manipulation.} In this stage, we perform transformations to simulate variations in acoustic states for the intervention. Given target and reference stems, the manipulated signals are computed as: $\tilde{s}^{(tgt)}, \tilde{s}^{(ref)} = F_{aug}(s^{(tgt)}, s^{(ref)}, c)$.


\begin{enumerate}[label=(\alph*)]
    \item \textbf{Volume Scaling}: Adjusting the amplitude of an audio signal to simulate variations in loudness. Given an audio signal $s(t)$, volume scaling applies a multiplicative factor $\alpha \in \mathbb{R}^{+}$: $\tilde{s}(t) = \alpha \cdot s(t).$
    \item \textbf{Rhythm Stretching}: Modifying the rhythm of an audio signal by using short-time Fourier transform (STFT), phase vocoder, and inverse STFT, which are implemented with librosa~\citep{mcfee_librosalibrosa_2025}, to manipulate the signal along the time axis in the time-frequency domain. Given an audio signal $s$, rhythm stretching applies a stretch factor $\gamma \in \mathbb{R}^{+}$ through the pitch-preserving operator $\mathrm{TS}_\gamma$, which maps a signal of duration $T$ to one of duration $T/\gamma$ while leaving its spectral content unchanged: $\tilde{s} = \mathrm{TS}_\gamma(s)$, where $\gamma > 1$ yields a faster rhythm and $\gamma < 1$ a slower one.
    \item \textbf{Temporal Masking}: Masking portions of the audio signal along the time axis, specified by a time region in $\mathcal{T} = [t_0,t_0+\Delta t]$, where $t_0 \sim U(0, T-\Delta t)$ refers to a randomly chosen start index; $\Delta t$ refers to mask length (duration); $T$ refers to length of audio signal: $\tilde{s}(t) = \mathbf{1}[t \notin \mathcal{T}] \cdot s(t).$
    \item \textbf{Sounding/Muted}: A special case of Temporal Masking, where we simulate a single sound source within multiple audible objects in the scene. If $\mathcal{T} = \varnothing$, the entire signal is preserved as $\tilde{s}(t) = s(t)$; If $\mathcal{T} = [0,T]$, the entire signal is dropped as $\tilde{s}(t) = 0$.
\end{enumerate}

\paragraph{Counterfactual Composition.} Lastly, we create the interventional mixture $\tilde{s}$ by mixing the manipulated signals. We then sample a counterfactual expression $e$ from predefined templates given $c$. This produces the final counterfactual sample $\tilde{d} = \{d^{(v)}, d^{(m)}, \tilde{s}, e\} \in \tilde{D}$, which retains the mask sequence $d^{(m)}$ of the sample it derives from, while the pairing of $\tilde{s}$ with $e$ determines that $d^{(m)}$ is the correct target, breaking the visual-text shortcut.

\subsection{MISA: MERT-based Instructed Segmentation Assistant}

\begin{figure}[!t]
    \centering
    \includegraphics[width=1.0\linewidth]{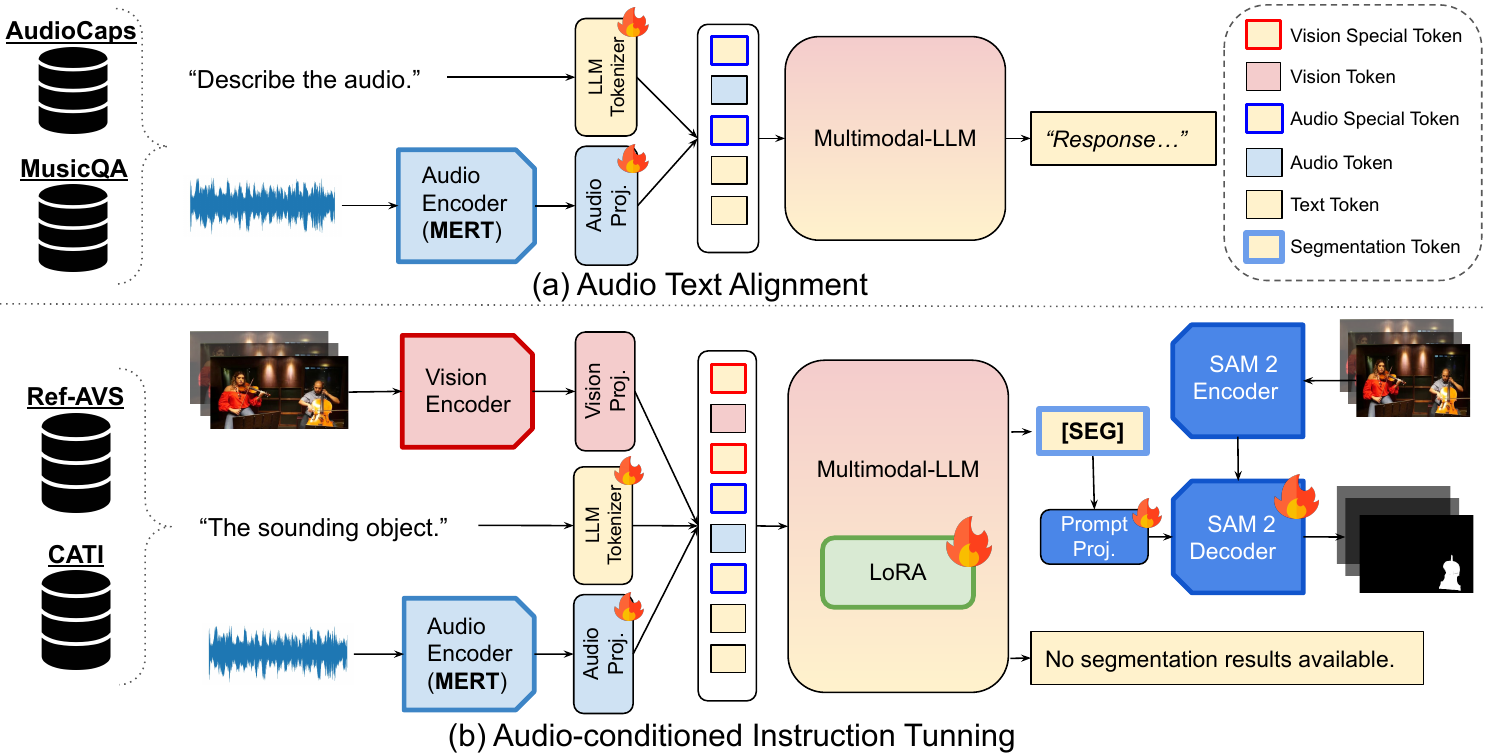}
    \caption{\textbf{MISA.} (a) Audio-Text Alignment: We train the Audio Projector and Text Tokenizer in this stage, while other parameters are frozen. (b) Audio-conditioned Instruction Tuning: We finetune the Audio Projector, Text Tokenizer, Prompt Projector, SAM 2 Decoder, while other parameters are frozen. In addition, Multimodal-LLM is fine-tuned via LoRA~\citep{hu_lora_2021}.}
    \label{fig:model}
\end{figure}

While CATI provides the necessary interventional data, the model architecture must be capable of resolving the acoustic attributes it manipulates. Thus, we propose \textbf{MISA} (\textbf{M}ERT-based \textbf{I}nstructed \textbf{S}egmentation \textbf{A}ssistant), an audio-video MLLM-based segmentation model that integrates MERT~\citep{li_mert_2023} as its audio encoder. MISA aligns audio representations with language via audio-text alignment and instruction-style training, and uses a rejection-supervision strategy for unavailable references. Figure~\ref{fig:model} illustrates the training procedure of our proposed MISA model.

\paragraph{Model Architecture.} We start from a MLLM-based segmentation framework, which includes a MLLM for multimodal understanding and a segmentation model for mask generation. We adopt Sa2VA-1B~\citep{yuan_sa2va_2025} as our backbone, which consists of 1) a Visual Encoder~\citep{chen_internvl_2024}, followed by a two-layer MLP Vision Projector, 2) a LLM backbone~\citep{qwen_qwen25_2025}, a two-layer MLP Prompt Projector for projecting the $[SEG]$ token, which is a special token for segmentation prompting, and 3) a SAM 2 model~\citep{ravi_sam_2024}. Next, we integrate MERT~\citep{li_mert_2023} as the audio encoder, followed by a two-layer MLP Audio Projector.

Given video frames with audio and an expression, the visual branch processes $K$ frames individually, producing vision tokens $V = \{v_1, v_2,\dots,v_K\}$, where $v_k \in \mathbb{R}^{L_{v} \times d}$ represents $L_{v}$ vision tokens for the $k$-th frame; the audio branch processes the audio and produces audio tokens $a \in \mathbb{R}^{L_a \times d}$; and the expression is embedded as $x \in \mathbb{R}^{L_{x} \times d}$, where $L_x$ is the number of text tokens. We then organize the tokens into a single sequence input for the MLLM, $X = \{x_v, v_1, v_2,\dots, v_K, x_a, a, x\}$, where $x_v, x_a \in \mathbb{R}^{1 \times d}$ are special tokens for the vision and audio streams. The MLLM is trained to generate a $[SEG]$ token embedding $x_s \in \mathbb{R}^{1 \times d}$, which is used as a prompt to guide the segmentation model in producing a mask sequence $M = \{m_1, m_2,\dots, m_K\}$, where $m_k \in \mathbb{R}^{Height \times Width}$.

\paragraph{Training Paradigm and Objectives.} Our training paradigm includes an audio-text alignment stage and an audio-conditioned instruction tuning stage. Injecting a new modality into MLLM requires pretraining with modality-specific datasets, hence we use AudioCaps~\citep{kim_audiocaps_2019} and MusicQA~\citep{liu_music_2023} to build representation alignment. During this stage, we employ an autoregressive cross-entropy loss, $L_{txt}$, to train the model on audio captioning tasks. The objective of $L_{txt}$ is to align the acoustic representations from the audio encoder MERT with the MLLM's text embedding space. By training the model to ``describe the audio'', we ensure that the audio tokens are semantically meaningful to the MLLM prior to fine-tuning for segmentation.

Next, we perform audio-conditioned instruction tuning for the Ref-AVS task. We optimize the model by the combination of autoregressive cross-entropy loss $L_{txt}$ and segmentation loss $L_{seg}$ composed with binary cross-entropy loss and dice loss. In practice, the object described by an expression may be unavailable (e.g., the query targets a ``sounding object'' but no object is sounding within the visual scene). Unlike prior works, which typically enforce the segmentation model to produce a zero mask given unavailable references, we choose to bypass segmentation in these cases to avoid hindering the model's ability to distinguish valid signals. Instead, the model is trained to output a text-based rejection response (i.e., ``No segmentation results available.'') if the reference is unavailable, denoted $a(d) = 0$ for a sample $d$. This Rejection Supervision training objective is modified as follows:


\begin{equation}
\mathcal{L}_{\text{instruction}} =
\begin{cases}
\mathcal{L}_{\text{txt}} + \mathcal{L}_{\text{seg}}, & \text{if } a(d) = 1, \\
\mathcal{L}_{\text{txt}}, & \text{otherwise.}
\end{cases}
\end{equation}

\section{C-Ref-AVSBench}
\label{sec:c_ref_avsbench}
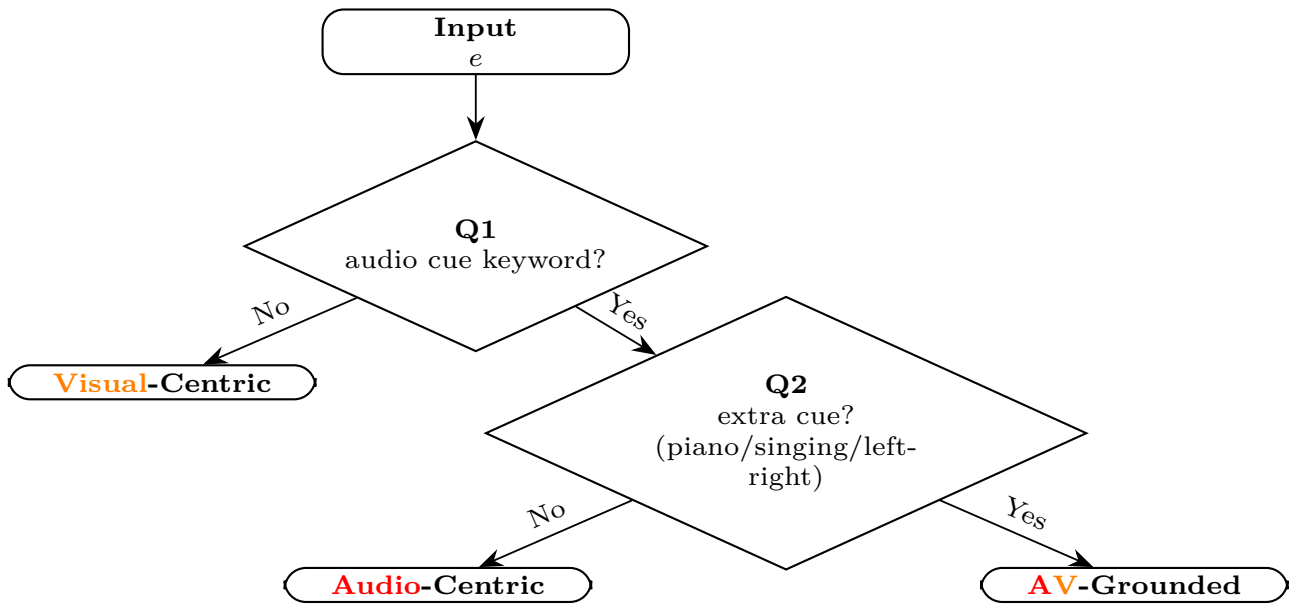
\begin{wrapfigure}[16]{!r}{0.60\linewidth}
    \centering
    \begin{tikzpicture}[
        node distance=6mm and 3.5mm,
        every node/.style={font=\scriptsize},
        box/.style={draw, rounded corners, align=center, inner sep=2.0pt, text width=0.27\linewidth},
        decision/.style={draw, diamond, aspect=2.2, align=center, inner sep=0.8pt, text width=0.30\linewidth},
        arrow/.style={-{Stealth[length=1.6mm]}, line width=0.35pt},
        scale=0.72,
        transform shape
    ]

    \node[box] (inp) {\textbf{Input}\\$e$};

    \node[decision, below=of inp] (q1) {\textbf{Q1}\\audio cue keyword?};

    \node[box, below left=of q1, xshift=-0.5mm] (vis) {\textbf{{\color{orange}Visual}-Centric}};
    \node[decision, below right=of q1, xshift=0.5mm] (q2) {\textbf{Q2}\\extra cue?\\(piano/singing/left-right)};

    \node[box, below left=of q2, xshift=-0.5mm] (audio) {\textbf{{\color{red}Audio}-Centric}};
    \node[box, below right=of q2, xshift=0.5mm] (av) {\textbf{{\color{red}A}{\color{orange}V}-Grounded}};

    \draw[arrow] (inp) -- (q1);
    \draw[arrow] (q1) -- node[above, sloped] {No} (vis);
    \draw[arrow] (q1) -- node[above, sloped] {Yes} (q2);
    \draw[arrow] (q2) -- node[above, sloped] {No} (audio);
    \draw[arrow] (q2) -- node[above, sloped] {Yes} (av);

    \end{tikzpicture}
    \caption{Workflow for splitting expressions into {\color{orange}Visual}-Centric, {\color{red}A}{\color{orange}V}-Grounded, and {\color{red}Audio}-Centric subsets for modality-specific evaluation.\label{fig:c_refavs_split_tree}}
\end{wrapfigure}

We propose \textbf{C-Ref-AVSBench}, refined from the Ref-AVSBench~\citep{wang2024refavs} Seen subset, to enable \emph{modality-specific} evaluation. A single aggregate score can hide weak audio grounding: models may appear strong by exploiting visual-text shortcuts, even when the expression requires audio cues. To diagnose such spurious visual-text reliance, we split expressions into three categories: \textbf{Audio-Centric}, \textbf{AV-Grounded}, and \textbf{Visual-Centric}. Audio-Centric and AV-Grounded require audio cues, while Visual-Centric does not.

We label each expression using keyword-based rules, summarized in the decision tree in Figure~\ref{fig:c_refavs_split_tree}. First, we detect whether an expression contains audio-related keywords (e.g., ``sound'', ``sounding'', ``audio''). If not, we label it as \textbf{Visual-Centric}. Otherwise, we further distinguish whether the expression also contains explicit visual/semantic/spatial cues (e.g., object names like ``piano'', actions like ``singing'', or spatial relations like ``left of''). If such cues exist, we label it as \textbf{AV-Grounded}; otherwise, it is labeled as \textbf{Audio-Centric}.

These labels support modality-specific assessment and help reduce lexical leakage when evaluating audio grounding. For example, ``The loudest sounding object'' is labeled as \textbf{Audio-Centric} to directly test whether the model relies on audio. In contrast, ``The sounding object louder than piano'' is labeled as \textbf{AV-Grounded}, since the explicit semantic keyword ``piano'' can enable a strong visual-text shortcut (segmenting by recognizing the instrument), which is different from audio-only disambiguation. In addition, we add extra subcategories for Audio-Centric expressions: \textbf{Volume}, \textbf{Temporal}, and \textbf{Rhythm}, based on keywords such as ``loudest'', ``fastest'', and ``longest'', as references.

Furthermore, we find that several videos occur in both the training and testing sets. Although they are sampled from different timestamps, this can misinterpret modality-specific performance due to memorization of near-duplicate visual scenes paired with fixed expressions. We remove a test clip whenever its source YouTube ID appears in any training clip. A comprehensive analysis of this data leakage and the resulting benchmark statistics are available in the Appendix~\ref{sec:app_benchmark}.

\section{Experimental Results}
\label{sec:experimental_results}
\subsection{Experimental Settings}

\paragraph{Datasets.} We evaluate our methods on the Ref-AVSBench~\citep{wang2024refavs}. It consists of a training set (2,908 videos), a validation set (276 videos), and a testing set (818 videos).  The testing set is divided into three subsets: \textit{Seen} (292 videos) with trained categories, \textit{Unseen} (269 videos) with 13 novel categories, and \textit{Null}, which refers to nothing to segment. For the details, we evaluate through \textbf{C-Ref-AVSBench}. Full training hyperparameters are provided in Appendix~\ref{ref:training}.

\paragraph{Evaluation Metrics.} Following the evaluation protocol from~\citep{wang2024refavs,zhou_audiovisual_2022}, we adopt the Jaccard Index ($\mathcal{J}$), the F-score ($\mathcal{F}$), and their average ($\mathcal{J}\&\mathcal{F}$) as the primary evaluation metrics. For the Null set, we report $\mathcal{S}$, defined as the ratio between the predicted mask area and the background area (lower is better).


\begin{table}[!t]
    \caption{\textbf{Results on Ref-AVSBench.} Mix is the average of Seen and Unseen. $*$ denotes different implementations while $\dag$ denotes the usage of frozen SAM 2. {\setlength{\fboxsep}{1pt}\colorbox{lightgray}{Gray row}} is the visual-text SOTA. {\setlength{\fboxsep}{1pt}\colorbox{lightblue}{Blue row}} is our best model. Each result is from a single training run.}
    \label{tab:res_refavs}
    \centering
    \resizebox{\textwidth}{!}
    {
        \begin{tabular}{lll||ccc|ccc|ccc|c}
        \hline
        \multirow{2}{*}{Method} & \multirow{2}{*}{MLLM Arch.} & \multirow{2}{*}{Seg. Arch.} & \multicolumn{3}{c|}{Seen} & \multicolumn{3}{c|}{Unseen} & \multicolumn{3}{c|}{Mix (S$+$U)} & \multicolumn{1}{c}{Null} \\
        & & & $\mathcal{J}$ & $\mathcal{F}$ & $\mathcal{J}\&\mathcal{F}$ & $\mathcal{J}$ & $\mathcal{F}$ & $\mathcal{J}\&\mathcal{F}$ & $\mathcal{J}$ & $\mathcal{F}$ & $\mathcal{J}\&\mathcal{F}$ & $\mathcal{S}$ \\
        \hline
        \multicolumn{3}{l||}{\textit{Multimodal-based methods}} & & & & & & & & & & \\
        EEMC~\citep{wang2024refavs} & - & M2F & 34.2 & 51.3 & 42.8 & 49.5 & 64.8 & 57.0 & 41.9 & 58.1 & 50.0 & \textbf{0.7} \\
        SAM2-LOVE~\citep{wang_sam2-love_2025} & - & SAM 2 & 43.5 & 51.9 & 47.7 & 66.5 & 72.3 & 69.4 & 55.0 & 62.1 & 58.5 & 23.0 \\
        TSAM~\citep{radman_tsam_2025} & - & SAM & 43.4 & 56.8 & 50.1 & 54.6 & 66.4 & 60.5 & 49.0 & 61.6 & 55.3 & 1.7 \\
        AuralSAM2~\citep{liu_auralsam2_2025} & - & SAM 2 & 56.2 & 61.2 & 58.7 & 68.7 & 74.4 & 71.5 & 62.4 & 67.8 & 65.1 & 6.5 \\
        PRIMED~\citep{he_primed_2026} & - & SAM 2 & 66.0 & 71.5 & 68.8 & 71.8 & 74.3 & 73.1 & 68.9 & 72.9 & 70.9 & 1.5 \\
        \hline
        \multicolumn{3}{l||}{\textit{MLLM-based methods}} & & & & & & & & & & \\
        Crab~\citep{du_crab_2025} & LLaMA2-7B-Chat & SAM$^*$ & 40.5 & 58.0 & 49.3 & 45.6 & 63.0 & 54.3 & 43.1 & 60.5 & 46.2 & - \\
        OISA-1B~\citep{ying_towards_2025} & InternVL2.5-1B & M2F$^*$ & 51.7 & 58.7 & 55.2 & 58.3 & 65.1 & 61.7 & 54.5 & 61.4 & 58.0 & 9.8 \\
        Omni-R1~\citep{zhong_omni-r1_2025} & Qwen2.5-Omni-7B & SAM 2$^\dag$ & 43.0 & 51.4 & 47.2 & 63.1 & 69.3 & 66.2 & 53.1 & 60.4 & 56.7 & - \\
        TGS-Agent~\citep{zhou_think_2025} & LLaMA2-7B-Chat & SAM 2$^\dag$ & 49.5 & 60.4 & 54.9 & 73.2 & 80.6 & 76.9 & 61.3 & 70.5 & 65.9 & 3.5 \\
        AURORA~\citep{luo_aurora_2025} & VideoLLaMA2-7B & SAM & 63.2 & 72.8 & 68.0 & 69.7 & 76.4 & 73.0 & 66.5 & 74.6 & 70.1 & - \\
        MAR3~\citep{zhao_mar3_2026} & Qwen3-30B-A3B-Instruct & SAM 3 & 56.1 & 68.2 & 62.2 & 72.1 & 80.2 & 76.2 & 64.1 & 74.2 & 69.2 & - \\
        SimToken~\citep{jin_simtoken_2025} & Chat-UniVi-7B-1.5 & SAM & 72.0 & 81.3 & 76.7 & 69.8 & 79.1 & 74.5 & 70.9 & 80.2 & 75.6 & 1.2 \\
        \rowcolor{lightgray}
        Sa2VA-1B~\citep{yuan_sa2va_2025} & InternVL2.5-1B & SAM 2 & 75.3 & 85.4 & 80.3 & 81.1 & 87.9 & 84.5 & 78.2 & 86.6 & 82.4 & 7.9 \\
        \hline
        \hline
        \multicolumn{3}{l||}{\textit{\textbf{Ours}}} & & & & & & & & & & \\
        MISA & InternVL2.5-1B & SAM 2 & 76.4 & 86.5 & 81.4 & 80.7 & \textbf{88.4} & 84.6 & 78.6 & 87.5 & 83.0 & 7.0 \\
        \rowcolor{lightblue}
        MISA $+$ CATI & InternVL2.5-1B & SAM 2 & \textbf{77.0} & \textbf{87.0} & \textbf{82.0} & \textbf{81.3} & 88.2 & \textbf{84.7} & \textbf{79.1} & \textbf{87.6} & \textbf{83.4} & 1.3 \\
        \hline
        \end{tabular}
    }
\end{table}

\subsection{Main Results}

We report results for \textbf{MISA} and \textbf{MISA $+$ CATI} (without/with Counterfactual Audio-Text Intervention). We include prior Ref-AVS methods as well as a strong visual-text baseline (a finetuned Sa2VA-1B~\citep{yuan_sa2va_2025}, which is finetuned by us and using only visual and text as inputs).

\paragraph{Ref-AVSBench.} Table~\ref{tab:res_refavs} reports the overall performance on Ref-AVSBench. Our method achieves the best overall performance, improving the Mix $J\&F$ score from $82.4\%$ to $83.4\%$ over the strong visual-text baseline Sa2VA-1B~\citep{yuan_sa2va_2025}. However, these aggregate improvements alone do not reveal whether a model relies on audio perception. Notably, both the visual-text baseline Sa2VA-1B, which completely excludes audio, and the recent Ref-AVS's SOTA SimToken~\citep{jin_simtoken_2025} achieve highly competitive overall performance, suggesting that the original Ref-AVSBench can largely be solved through visual-text reasoning. Three properties of the benchmark contribute to this. First, approximately $60\%$ of the Seen test clips share a source YouTube ID with a training clip, with near-identical visual content and semantically equivalent expressions (see Appendix~\ref{sec:app_benchmark}), so Seen performance partly reflects memorization of visual scenes. Second, Mix averages the Seen and Unseen subsets, whose category distributions differ, so the aggregate conflates two populations rather than characterizing either. Third, many scenes contain a single dominant sounding source, for which the sounding object is also the only salient object and is identifiable from vision alone. Consequently, the main benchmark is insufficient for evaluating whether performance gains originate from improved audio grounding or simply stronger visual-language representations. This limitation motivates the need for a modality-aware evaluation protocol.

\begin{table}[!t]
    \caption{\textbf{Results on C-Ref-AVSBench.} {\setlength{\fboxsep}{1pt}
    \colorbox{lightgray}{Gray row}} is the visual-text SOTA.
    {\setlength{\fboxsep}{1pt}\colorbox{lightblue}{Blue row}} is our best model. Results for most SOTA methods are obtained using their released models, while SimToken~\citep{jin_simtoken_2025} is retrained with their configuration. Each result is from a single training run; Table~\ref{tab:uncertainty} averages Sa2VA-1B, MISA and MISA + CATI over three seeds.}
    \label{tab:res_refavsclean}
    \centering
    \setlength{\tabcolsep}{2.5pt}
    \resizebox{\textwidth}{!}
    {
        \begin{tabular}{lll||ccc|ccc|ccc|ccc}
        \hline
        \multirow{2}{*}{Method} & \multirow{2}{*}{MLLM Arch.} & \multirow{2}{*}{Seg. Arch.} & \multicolumn{3}{c|}{\textbf{Audio-Centric}} & \multicolumn{3}{c|}{AV-Grounded} & \multicolumn{3}{c|}{Visual-Centric} & \multicolumn{3}{c}{\textbf{Overall}} \\
        & & & $\mathcal{J}$ & $\mathcal{F}$ & $\mathcal{J}\!\&\!\mathcal{F}$ & $\mathcal{J}$ & $\mathcal{F}$ & $\mathcal{J}\!\&\!\mathcal{F}$ & $\mathcal{J}$ & $\mathcal{F}$ & $\mathcal{J}\!\&\!\mathcal{F}$ & $\mathcal{J}$ & $\mathcal{F}$ & $\mathcal{J}\!\&\!\mathcal{F}$ \\
        \hline
        \textit{SOTA methods} & & & & & & & & & & & & & & \\
        EEMC~\citep{wang2024refavs} & - & M2F & 45.7 & 67.2 & 56.5 & 43.1 & 63.1 & 53.1 & 35.7 & 54.7 & 45.2 & 42.5 & 62.9 & 52.7 \\
        Crab~\citep{du_crab_2025} & LLaMA2-7B-Chat & SAM$^*$ & 39.9 & 61.3 & 50.6 & 22.5 & 43.4 & 32.9 & 21.5 & 40.7 & 31.1 & 28.0 & 48.7 & 38.4 \\ 
        OISA-1B~\citep{ying_towards_2025} & InternVL2.5-1B & M2F$^*$ & 65.5 & 72.6 & 69.1 & 66.3 & 72.5 & 69.4 & 62.9 & 69.7 & 66.3 & 65.4 & 72.0 & 68.7 \\
        TGS-Agent~\citep{zhou_think_2025} & LLaMA2-7B-Chat & SAM 2$^\dag$ & 62.0 & 73.7 & 67.8 & 49.8 & 61.1 & 55.5 & 53.0 & 63.7 & 58.3 & 54.5 & 65.8 & 60.2 \\
        SimToken~\citep{jin_simtoken_2025} & Chat-UniVi-7B-1.5 & SAM & 66.6 & 79.4 & 73.0 & 74.9 & 83.2 & 79.0 & 73.4 & 83.0 & 78.2 & 71.8 & 81.9 & 76.8 \\
        \rowcolor{lightgray}
        Sa2VA-1B~\citep{yuan_sa2va_2025} & InternVL2.5-1B & SAM 2 & 70.9 & 84.2 & 77.6 & \textbf{79.3} & 88.4 & 83.9 & \textbf{79.8} & \textbf{88.3} & \textbf{84.0} & 76.6 & 87.0 & 81.8 \\
        \hline
        \hline
        \textit{\textbf{Ours}} & & & & & & & & & & & & & & \\
        MISA & InternVL2.5-1B & SAM 2 & 76.2 & 87.2 & 81.7 & \textbf{79.3} & \textbf{89.3} & \textbf{84.3} & 78.2 & 87.5 & 82.9 & 78.1 & 88.3 & 83.2 \\
        \rowcolor{lightblue}
        MISA $+$ CATI & InternVL2.5-1B & SAM 2 & \textbf{81.6} & \textbf{91.2} & \textbf{86.4} & \textbf{79.3} & \textbf{89.3} & \textbf{84.3} & 78.6 & 88.1 & 83.4 & \textbf{79.9} & \textbf{89.7} & \textbf{84.8} \\ 
        \hline
        \end{tabular}
}
\end{table}

\paragraph{C-Ref-AVSBench.} Table~\ref{tab:res_refavsclean} provides this diagnosis by explicitly separating \textbf{Audio-Centric}, \textbf{AV-Grounded}, and \textbf{Visual-Centric} expressions according to their modality requirements. The results reveal that the apparent competitiveness observed in Table~\ref{tab:res_refavs} is largely driven by queries that can be solved using visual-text cues. For example, Sa2VA-1B~\citep{yuan_sa2va_2025} performs strongly not only on Visual-Centric expressions but also on AV-Grounded queries, where explicit semantic object names often provide sufficient visual cues for localization. Likewise, SimToken~\citep{jin_simtoken_2025} achieves competitive overall performance while exhibiting substantially smaller gains on Audio-Centric expressions compared with our method. In contrast, our approach is specifically optimized to improve audio reliance. \textbf{MISA} increases the Audio-Centric $\mathcal{J}\&\mathcal{F}$ from $77.6\%$ to $81.7\%$, demonstrating the effectiveness of the MERT audio encoder~\citep{li_mert_2023} for fine-grained audio grounding. After introducing \textbf{CATI}, Audio-Centric performance further improves to $86.4\%$ $J\&F$, while AV-Grounded and Visual-Centric performance remains essentially unchanged. This selective improvement indicates that CATI strengthens the model's reliance on acoustic evidence instead of simply boosting overall segmentation accuracy. Therefore, \textbf{C-Ref-AVSBench} exposes improvements that remain largely hidden under the aggregate Ref-AVSBench evaluation, providing a more faithful assessment of audio perception in Ref-AVS.

\begin{figure}[tb]
    \centering
    \includegraphics[width=1.0\linewidth]{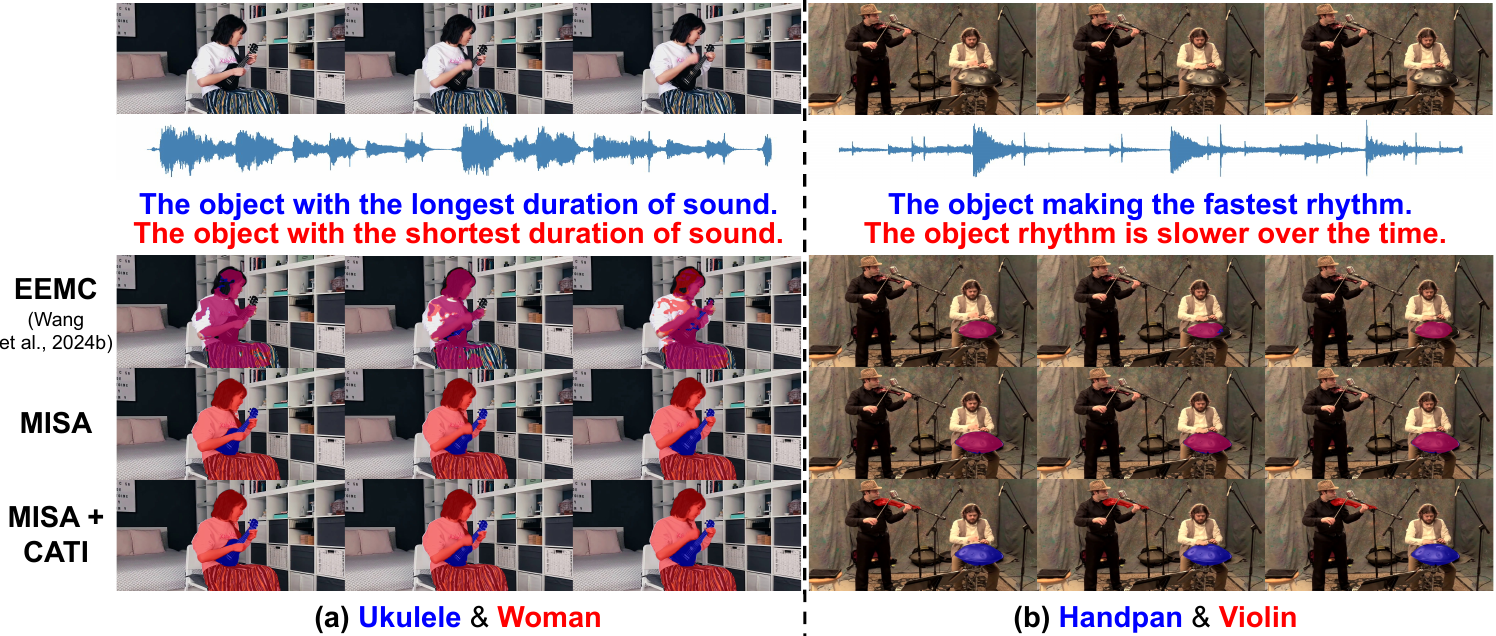}
    \caption{\textbf{Qualitative results across different expressions within audio-visual pairs.} Both examples show the results with Audio-Centric expression from EEMC, MISA, and MISA + CATI. Our method produces the high quality and precision segmentation compared to EEMC.}
    \label{fig:qua_main}
\end{figure}

\paragraph{Qualitative Results.} Figure~\ref{fig:qua_main} visualizes two representative examples. Compared to EEMC, our model produces more accurate masks for Audio-Centric expressions, suggesting stronger audio grounding rather than relying on visually salient distractors. Moreover, comparing \textbf{MISA} vs. \textbf{MISA $+$ CATI} highlights the effect of counterfactual audio synthesis: CATI helps correct challenging failure cases where the model must disambiguate targets based on subtle acoustic cues.


\begin{table}[tb]
    \caption{\textbf{Cross-dataset Evaluation on MS3 within Ref-AVS setting.} {\setlength{\fboxsep}{1pt}\colorbox{lightgray}{Gray row}} is the visual-text SOTA. {\setlength{\fboxsep}{1pt}\colorbox{lightblue}{Blue row}} is our best model. Results for SOTA Ref-AVS methods are obtained using their released models, while SimToken~\citep{jin_simtoken_2025} is retrained with their configuration. Each result is from a single training run.}
    \label{tab:zero_shot_openavs}
    \centering
    \setlength{\tabcolsep}{2.5pt}
    {
    \begin{tabular}{lcc||cc}
        \hline
        \multirow{2}{*}{Method} & \multicolumn{2}{c||}{Supervised dataset} & \multicolumn{2}{c}{\textbf{MS3}} \\
        & Ref-AVSBench & Extra & $\mathcal{J}$ & $\mathcal{F}$ \\
        \hline
        \textit{Ref-AVS SOTA methods} & & & & \\
        OISA-1B~\citep{ying_towards_2025} & $\checkmark$ & $\checkmark$ & 45.7 & 60.7 \\
        TGS-Agent~\citep{zhou_think_2025} & $\checkmark$ & & 40.3 & 50.2 \\
        SimToken~\citep{jin_simtoken_2025} & $\checkmark$ & & 40.5 & 56.3 \\
        \rowcolor{lightgray}
        Sa2VA-1B~\citep{yuan_sa2va_2025} & $\checkmark$ & & 39.4 & 55.1 \\
        \hline
        \hline
        \textbf{\textit{Ours}} & & & & \\
        MISA & $\checkmark$ & & 40.7 & 64.4 \\
        \rowcolor{lightblue}
        MISA $+$ CATI & $\checkmark$ & & \textbf{58.0} & \textbf{72.5} \\
        \hline
    \end{tabular}
    }
\end{table}

\paragraph{Cross-dataset Evaluation.} To validate that our framework utilizes the audio modality rather than exploiting dataset-specific visual-text shortcuts, we perform a cross-dataset evaluation on the MS3 subset of AVSBench~\citep{zhou_audiovisual_2022} using the fixed prompt ``The sounding object''. MS3 mixtures contain several simultaneously sounding objects, so the sounding target cannot be identified from visual saliency alone. To avoid an unfair methodology mismatch, we compare strictly against Ref-AVS methods evaluated under this identical protocol, summarized in Table~\ref{tab:zero_shot_openavs}. Videos shared between the Ref-AVSBench training set and the AVSBench MS3 test set ($5$ videos) are excluded from this evaluation.

We observe that transferring traditional Ref-AVS models to MS3 is exceptionally challenging, as most existing methods degrade due to strict visual-text dependencies. In this setting, \textbf{MISA + CATI} achieves the highest MS3 scores (58.0\% $\mathcal{J}$ and 72.5\% $\mathcal{F}$). The improvement on both C-Ref-AVSBench and MS3 suggests that the gains are not limited to the benchmark-specific distribution. Note that MS3 uses a single fixed prompt, so it evaluates sounding-source localization rather than discrimination among acoustic attributes.

\subsection{Ablation Studies and Methodology Comparisons}
\label{ref:ablations}

Tables in this section report $95\%$ confidence intervals from a bootstrap over the $115$ test videos.

\begin{table}[!tb]
    \caption{\textbf{Three-seed training analysis.} Each configuration is trained with three seeds; values are the mean over seeds and $\pm$ is the half-width of a $95\%$ confidence interval combining the video-clustered bootstrap and the across-seed term. Gain is the paired difference of MISA $+$ CATI over that row, computed per sample on the shared videos.}
    \label{tab:uncertainty}
    \centering
    \setlength{\tabcolsep}{2.5pt}
    \resizebox{\textwidth}{!}
    {
    \begin{tabular}{l||cc|cc|cc|cc}
        \hline
        \multirow{2}{*}{Method} & \multicolumn{2}{c|}{Audio-Centric} & \multicolumn{2}{c|}{AV-Grounded} & \multicolumn{2}{c|}{Visual-Centric} & \multicolumn{2}{c}{Overall} \\
        & $\mathcal{J}$\&$\mathcal{F}$ & Gain & $\mathcal{J}$\&$\mathcal{F}$ & Gain & $\mathcal{J}$\&$\mathcal{F}$ & Gain & $\mathcal{J}$\&$\mathcal{F}$ & Gain \\
        \hline
        \rowcolor{lightblue}
        MISA $+$ CATI & \textbf{85.2 $\pm$ 4.0} & - & 83.7 $\pm$ 3.4 & - & 83.4 $\pm$ 4.2 & - & \textbf{84.1 $\pm$ 2.6} & - \\
        \hline
        \hline
        \rowcolor{lightgray}
        Sa2VA-1B~\citep{yuan_sa2va_2025} & 78.0 $\pm$ 5.1 & \textbf{7.2 $\pm$ 3.9} & 83.6 $\pm$ 3.4 & 0.1 $\pm$ 1.0 & 83.7 $\pm$ 4.1 & -0.4 $\pm$ 1.8 & 81.7 $\pm$ 2.8 & \textbf{2.4 $\pm$ 1.5} \\
        MISA & 81.0 $\pm$ 4.4 & \textbf{4.2 $\pm$ 2.9} & 83.4 $\pm$ 3.3 & 0.3 $\pm$ 1.5 & 83.3 $\pm$ 4.2 & 0.1 $\pm$ 1.7 & 82.6 $\pm$ 2.7 & \textbf{1.6 $\pm$ 1.3} \\

    \end{tabular}
    }
\end{table}

\paragraph{Multi-seed training analysis.} Each result reported so far comes from a single training run. To quantify the remaining training-seed variance, Table~\ref{tab:uncertainty} repeats the three principal configurations over 3 seeds, reporting the mean across seeds with an interval that combines the bootstrap and across-seed components. Because all three are evaluated on the same videos, the Gain column reports a paired difference, computed per sample and then averaged, with its interval estimated from the matched samples. The marginal intervals of the three methods overlap, while the paired Audio-Centric gain of \textbf{MISA + CATI} is \textbf{$7.2 \pm 3.9$} over Sa2VA-1B and 4.2 $\pm$ 2.9 over MISA, both positive; the AV-Grounded and Visual-Centric gains do not differ from zero.

\paragraph{MISA Ablation Studies.} Domain-specific alignment is essential for bridging the gap between acoustic features and large language model reasoning. We ablate the choice of audio encoder, alignment datasets, and rejection supervision to justify these design decisions.

\begin{table}[!t]
    \begin{minipage}[t]{0.49\textwidth}
    \caption{\textbf{Ablation study of audio encoder.}}
    \label{tab:abs_arch}
    \centering
    \renewcommand{\arraystretch}{1.2}
    \resizebox{\textwidth}{!}
    {
        \begin{tabular}{l||cc}
        \hline
        Audio Encoder & \textbf{Audio-Centric} & \textbf{Overall} \\
        \hline
        BEATs~\citep{chen_beats_2023} & 83.2 $\pm$ 4.5 & 83.1 $\pm$ 2.9 \\
        Whisper~\citep{radford_robust_2023} & 81.6 $\pm$ 4.8 & 83.0 $\pm$ 2.6 \\
        \hline
        \textbf{\textit{Ours}} & & \\
        MERT~\citep{li_mert_2023} & \textbf{86.4 $\pm$ 3.7} & \textbf{84.8 $\pm$ 2.4} \\ 
        \hline
        \end{tabular}
    }
    \end{minipage}
    \begin{minipage}[t]{0.49\textwidth}
    \caption{\textbf{Ablation study of alignment datasets.}}
    \label{tab:abs_alignment}
    \centering
    \renewcommand{\arraystretch}{1.0}
    \resizebox{\textwidth}{!}
    {
        \begin{tabular}{cc||cc}
        \hline
        AudioCaps & MusicQA & \textbf{Audio-Centric} & \textbf{Overall} \\
        \hline
        & & 77.8 $\pm$ 5.5 & 80.9 $\pm$ 2.9 \\
        $\checkmark$ & & 83.6 $\pm$ 4.5 & 82.1 $\pm$ 3.1 \\
        & $\checkmark$ & 82.8 $\pm$ 5.1 & 81.6 $\pm$ 3.1 \\
        \hline
        \multicolumn{2}{c||}{\textbf{\textit{Ours}}} & & \\
        $\checkmark$ & $\checkmark$ & \textbf{86.4 $\pm$ 3.7} & \textbf{84.8 $\pm$ 2.4} \\ 
        \hline
        \end{tabular}
    }
    
    \end{minipage}
\end{table}

Audio Encoder Selection: As shown in Table~\ref{tab:abs_arch}, integrating MERT~\citep{li_mert_2023} as the audio encoder outperforms general-purpose encoders like BEATs~\citep{chen_beats_2023} and Whisper~\citep{radford_robust_2023} for the Ref-AVS task. Because MERT is pretrained on music and part of the benchmark is musical, this ablation does not isolate the effect of the pretraining domain from that of the representation itself. Appendix~\ref{ref:category} reports the per-category breakdown.

\begin{wraptable}{!r}{0.45\textwidth}
    \caption{\textbf{Ablation study of rejection supervision.}}
    \label{tab:abs_reject}
    \centering
    \renewcommand{\arraystretch}{0.8}
    \resizebox{0.45\textwidth}{!}
    {
        \begin{tabular}{l||cc|c}
        \hline
        \multirow{3}{*}{\makecell{Rejection\\Supervision}} & \multicolumn{2}{c|}{C-Ref-AVSBench} & Ref-AVSBench\\
        & \textbf{Audio-Centric} & \textbf{Overall} & Null \\
        & \multicolumn{2}{c|}{$\mathcal{J}\&\mathcal{F}$} & $\mathcal{S}$ \\
        \hline
        Without & 82.3 $\pm$ 4.4 & 83.8 $\pm$ 2.5 & 1.3 $\pm$ 1.2 \\
        With \textbf{(Ours)} & \textbf{86.4 $\pm$ 3.7} & \textbf{84.8 $\pm$ 2.4} & 1.3 $\pm$ 1.2 \\ 
        \hline
        \end{tabular}
    }
    
\end{wraptable}

Alignment Datasets: Utilizing both AudioCaps and MusicQA for pre-alignment (see Table~\ref{tab:abs_alignment}) ensures that audio tokens are semantically meaningful to the LLM before fine-tuning.

Rejection Supervision: Both rows of Table~\ref{tab:abs_reject} are trained with CATI, so this ablation isolates the routing mechanism and not the Null improvement itself. The Null improvement is attributable to CATI: MISA without CATI still segments silent visible instruments on the Null set ($\mathcal{S}=7.0$, Table~\ref{tab:res_refavs}), and CATI suppresses these false positives ($\mathcal{S}=1.3$). The Null samples in Ref-AVS are few, and without CATI the audio branch carries little usable signal, so the model instead relies on the visual-text shortcut and segments a visible instrument; CATI makes the audio branch informative enough to indicate that nothing is sounding. Supervising the decoder with all-zero masks reaches the same $\mathcal{S}=1.3$ but penalizes it on visible objects, costing $4.1$ $\mathcal{J}\&\mathcal{F}$ on Audio-Centric expressions; routing unavailable referents to a text rejection preserves $\mathcal{S}=1.3$ without that cost.

\begin{wraptable}{!r}{0.5\textwidth}
    \caption{\textbf{Ablation study of State Manipulation methods within CATI.}}
    \label{tab:abs_augmentation}
    \centering
    \renewcommand{\arraystretch}{0.8}
    \resizebox{0.5\textwidth}{!}
    {
        \begin{tabular}{ccccc||cc}
        \hline
        \multicolumn{5}{c||}{Manipulation} & \multirow{2}{*}{\textbf{Audio-Centric}} & \multirow{2}{*}{\textbf{Overall}} \\
        V. & T. & R. & S. & M. & & \\
        \hline
        & & & & & 81.7 $\pm$ 4.7 & 83.2 $\pm$ 2.7 \\
        \hline
        $\checkmark$ & & & & & 81.7 $\pm$ 4.6 & 83.4 $\pm$ 2.6 \\
        & $\checkmark$ & & & & 84.5 $\pm$ 4.0 & 83.8 $\pm$ 2.6  \\
        & & $\checkmark$ & & & 82.4 $\pm$ 4.6 & 83.3 $\pm$ 2.7  \\
        & & & $\checkmark$ & & 84.5 $\pm$ 4.0 & 83.8 $\pm$ 2.6 \\
        \hline
        \multicolumn{5}{c||}{\textbf{\textit{Ours}}} & & \\
        $\checkmark$ & $\checkmark$ & $\checkmark$ & $\checkmark$ & $\checkmark$ & \textbf{86.4 $\pm$ 3.7} & \textbf{84.8 $\pm$ 2.4} \\
        \hline
        \end{tabular}
    }
\end{wraptable}

\paragraph{CATI Manipulation Studies.} The effectiveness of CATI relies on the synergy between precise audio manipulation and structural semantic pairing. While CATI utilizes diverse expressions (e.g., ``loudest'', ``fastest'') and manipulations, we observe that even the use of the ``sounding object'' template alone contributes to substantial performance gains. By pairing this simple expression with counterfactual audio where only one source is active (the ``Sounding/Muted'' intervention), the model is forced to distinguish between an acoustic signal and background silence. As shown in Table~\ref{tab:abs_augmentation}, our results indicate that this fundamental grounding task acts as a baseline regularizer, improving the model's sensitivity to any acoustic presence before tackling finer-grained attributes like volume or rhythm.

\paragraph{Data-centric Comparisons.} Table~\ref{tab:abs_data_method} compares CATI with alternative data-centric strategies, reporting performance on C-Ref-AVSBench and MS3 (zero-shot $\mathcal{J}/\mathcal{F}$). Standard audio augmentations (i.e., RIR, SNR) and oversampling (duplicates the existing Audio-Centric samples in $D$ so that the total number of training samples matches $|D \cup \tilde{D}|$) yield limited or inconsistent improvements, while naively mixing an external dataset (MUSIC-AVQA) degrades C-Ref-AVSBench scores, suggesting domain mismatch. CoT generated data (TGS) transfers poorly to MS3, indicating that language-generated supervision alone does not guarantee robust audio grounding.

To separate the effect of the intervention from that of data diversity, we conduct an ablation study decoupling counterfactual audio from its semantic label. As shown in Table~\ref{tab:abs_data_method}, pairing synthesized audio mixtures ($SD+SM$) with original or randomized, inconsistent expressions leads to a significant performance drop across all metrics. Specifically, $SD+SM$ (\textit{random expression}) results in a decrease from $86.4$ to $77.2$ $\mathcal{J\&F}$ on the Audio-Centric subset and a drop from $72.5$ to $63.9$ $\mathcal{F}$ on the zero-shot MS3 benchmark. This performance gap indicates that the gain requires the acoustic state and the expression to be consistent, and is not obtained from data diversity alone. It does not by itself show that predictions respond correctly when the audio changes under a fixed expression, which we test directly in Section~\ref{ref:audio_ablations}.

\begin{table}[h]
    \caption{\textbf{Comparisons with data-centric methods.} $SD$ represents Source Decomposition; $SM$ represents State Manipulation; $CC$ represents Counterfactual Composition. $SD$ can also be viewed as synthetic matching strategy~\citep{liu_annotation-free_2024}.}
    \label{tab:abs_data_method}
    \centering
    \setlength{\tabcolsep}{2.5pt}
    {
        \begin{tabular}{l||cc|cc}
        \hline
        \multirow{2}{*}{Method} & \multicolumn{2}{c|}{C-Ref-AVSBench ($\mathcal{J}\&\mathcal{F}$)} & \multicolumn{2}{c}{MS3} \\
        & \textbf{Audio-Centric} & \textbf{Overall} & $\mathcal{J}$ & $\mathcal{F}$ \\
        \hline
        - & 81.7 $\pm$ 4.7 & 83.2 $\pm$ 2.7 & 40.7 $\pm$ 8.4 & 64.4 $\pm$ 7.2 \\
        \hline
        \textit{Joint Training Datasets} & & & & \\
        w/. MUSIC-AVQA~\citep{li_learning_2022} & 77.0 $\pm$ 5.1 & 80.7 $\pm$ 2.9 & 47.3 $\pm$ 8.6 & 63.6 $\pm$ 7.8 \\
        \hline
        \textit{Chain of Thought (CoT)} & & & & \\
        w/. TGS Generated~\citep{zhou_think_2025} & 82.7 $\pm$ 4.8 & 84.2 $\pm$ 2.5 & 30.8 $\pm$ 7.9 & 46.7 $\pm$ 8.1 \\
        \hline
        \textit{Standard Audio Augmentation} & & & & \\
        w/ RIR & 82.8 $\pm$ 5.0 & 84.0 $\pm$ 2.7 & 54.5 $\pm$ 7.8 & 69.8 $\pm$ 7.5 \\
        w/ SNR & 83.2 $\pm$ 4.6 & 83.4 $\pm$ 2.7 & 48.6 $\pm$ 8.3 & 67.2 $\pm$ 7.1 \\
        w/ RIR + SNR & 77.2 $\pm$ 5.8 & 81.4 $\pm$ 3.0 & 44.5 $\pm$ 8.7 & 63.5 $\pm$ 7.9 \\
        \hline
        \textit{Reweighting} & & & & \\
        w/. Oversample & 79.8 $\pm$ 4.9 & 82.2 $\pm$ 2.7 & 55.9 $\pm$ 8.0 & 70.5 $\pm$ 7.4 \\
        \hline
        \hline
        \textit{CATI} & & & & \\
        $SD$ & 83.7 $\pm$ 4.2 & 83.8 $\pm$ 2.7 & 48.8 $\pm$ 8.2 & 67.9 $\pm$ 6.9 \\
        $SD+SM$ (\textit{original expression}) & 80.6 $\pm$ 4.8 & 82.4 $\pm$ 2.7 & 56.6 $\pm$ 7.8 & 70.8 $\pm$ 7.6 \\
        $SD+SM$ (\textit{random expression}) & 77.2 $\pm$ 5.2 & 81.5 $\pm$ 2.9 & 42.8 $\pm$ 8.4 & 63.9 $\pm$ 7.7 \\
        $SD+SM+CC$ \textbf{(Ours)} & \textbf{86.4 $\pm$ 3.7} & \textbf{84.8 $\pm$ 2.4} & \textbf{58.0 $\pm$ 7.5} & \textbf{72.5 $\pm$ 7.2} \\
        \hline
        \end{tabular}
    }
\end{table}


\begin{figure}[!t]
    \centering
    \begin{minipage}[t]{0.49\textwidth}
        \centering
        \includegraphics[width=\linewidth]{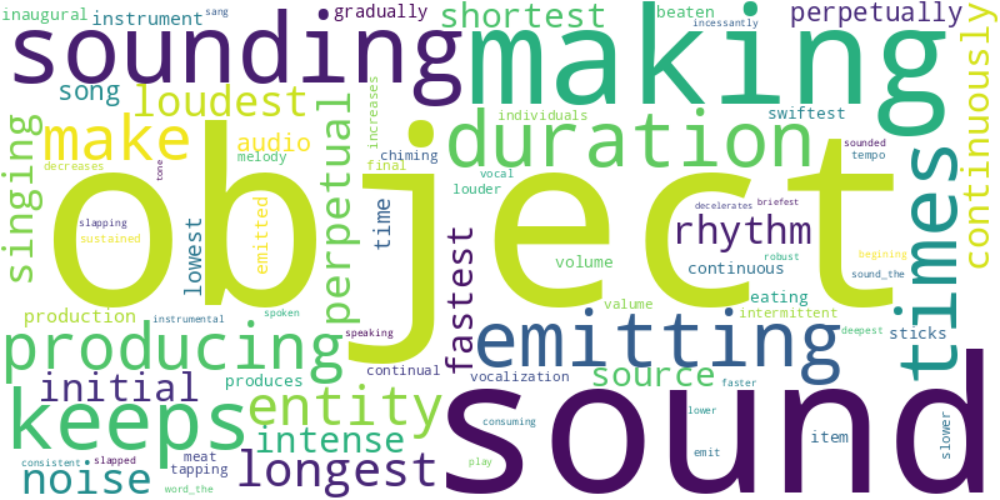}
        \caption{Wordcloud of original expressions.}
        \label{fig:wordcloud_original}
    \end{minipage}\hfill
    \begin{minipage}[t]{0.49\textwidth}
        \centering
        \includegraphics[width=\linewidth]{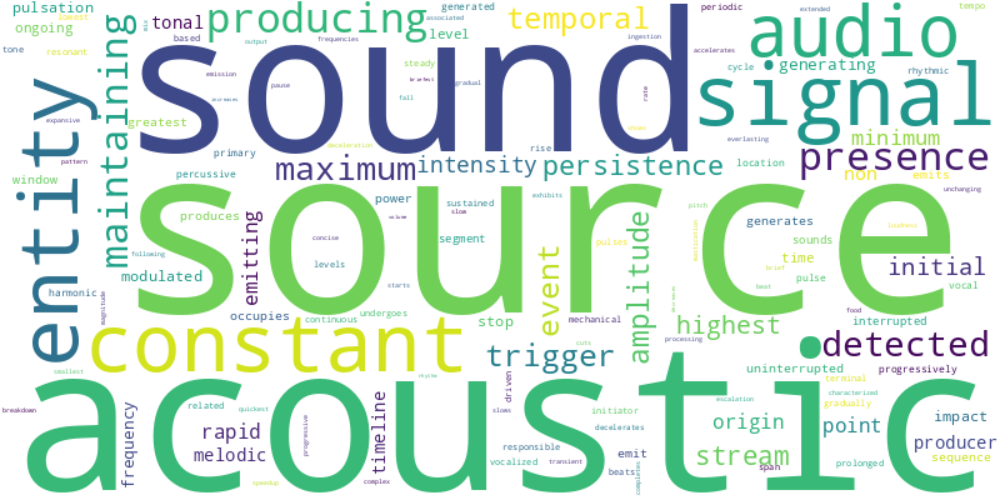}
        \caption{Wordcloud of rephrased expressions.}
        \label{fig:wordcloud_rephrased}
    \end{minipage}
\end{figure}

\begin{table}[!t]
    \caption{\textbf{Results of rephrased expressions.} $SD$ represents Source Decomposition; $SM$ represents State Manipulation; $CC$ represents Counterfactual Composition. {\setlength{\fboxsep}{1pt}\colorbox{lightgray}{Gray row}} is the visual-text SOTA.}
    \label{tab:rephrased_exp}
    \centering
    \renewcommand{\arraystretch}{1.1}
    \setlength{\tabcolsep}{2.5pt}
    \resizebox{\textwidth}{!}
    {
        \begin{tabular}{l||cc}
        \hline
        Method & C-Ref-AVSBench & \textbf{C-Ref-AVSBench Rephrased} \\
        \hline
        \textit{Baselines} & & \\
        \rowcolor{lightgray}
        Sa2VA-1B~\citep{yuan_sa2va_2025} & 77.6 $\pm$ 5.4 & 72.3 $\pm$ 5.8 \\
        Sa2VA-1B $+$ BEATs~\citep{chen_beats_2023} & 79.5 $\pm$ 4.7 & 75.3 $\pm$ 5.4 \\
        MISA & 81.7 $\pm$ 4.7 & 75.0 $\pm$ 5.2 \\
        \hline
        \textit{Data-centric methods w/. MISA} & & \\
        w/. MUSIC-AVQA~\citep{li_learning_2022} & 77.0 $\pm$ 5.1 & 67.9 $\pm$ 5.4 \\
        w/. TGS Generated~\citep{zhou_think_2025} & 82.7 $\pm$ 4.8 & 75.0 $\pm$ 5.1 \\
        w/ RIR & 82.8 $\pm$ 5.0 & 75.7 $\pm$ 5.5 \\
        w/ SNR & 83.2 $\pm$ 4.6 & 74.3 $\pm$ 5.6 \\
        w/ RIR + SNR & 77.2 $\pm$ 5.8 & 73.3 $\pm$ 6.1 \\
        w/. Oversample & 79.8 $\pm$ 4.9 & 70.5 $\pm$ 5.7 \\
        \hline
        \hline
        \textit{CATI w/. MISA} & & \\
        $SD$ & 83.7 $\pm$ 4.2 & 80.4 $\pm$ 4.4 \\
        $SD+SM$ (\textit{original expression}) & 80.6 $\pm$ 4.8 & 77.2 $\pm$ 5.1 \\
        $SD+SM$ (\textit{random expression}) & 77.2 $\pm$ 5.2 & 72.9 $\pm$ 5.7 \\
        $SD+SM+CC$ \textbf{(Ours)} & \textbf{86.4 $\pm$ 3.7} & \textbf{81.8 $\pm$ 4.3} \\
        \hline
        \end{tabular}
    }
    
\end{table}

\paragraph{Rephrased Expression Experiment.} To test the robustness of our model against lexical leakage and language-priors, we conducted a ``Rephrased Expression'' experiment. We utilize Gemini 3 to rephrase original Ref-AVSBench expressions into complex, linguistically diverse variants to evaluate robustness against lexical variation. By maintaining the acoustic intent while varying the lexical form, such as rephrasing ``fastest rhythm'' to ``most rapid acoustic pulsation'', we evaluate whether the model relies on linguistic priors or audio-text grounding. Figure~\ref{fig:wordcloud_original} and Figure~\ref{fig:wordcloud_rephrased} show the differences.

Results in Table~\ref{tab:rephrased_exp} demonstrate that standard data-centric methods (like RIR or oversampling) often degrade when faced with sophisticated rephrasing. In contrast, \textbf{MISA + CATI} maintains superior performance, indicating that our model does not depend on the surface form of the keyword patterns seen during training.  Appendix~\ref{ref:r2avs} reports an evaluation on R2-AVSBench~\citep{zhou_think_2025}, an existing rephrased-reference set whose paraphrases replace the acoustic attribute with world knowledge.

Appendix~\ref{sec:app_extra} provides two additional ablations supporting these design choices: a comparison of alternative source-separation methods used within CATI's Source Decomposition stage (Appendix~\ref{ref:sd}), and a broader architecture sweep varying the audio encoder, segmentation backbone, and MLLM backbone with and without CATI (Appendix~\ref{ref:arch}). Both confirm that the gains reported above are not artifacts of a single architectural configuration.

\subsection{Audio Grounding Ablations}
\label{ref:audio_ablations}

\begin{table}[!tb]
    \caption{\textbf{Counterfactual paired testing.} A pair counts as flipped when \emph{both} of its members reach $\mathcal{J} > 0.5$ on their own target. Non-overlap restricts the set to the six videos whose source YouTube ID appears in no training clip; Rephrased replaces the expressions with paraphrases.}
    \label{tab:counterfactual_testing}
    \centering
    \resizebox{\textwidth}{!}
    {
    \begin{tabular}{l||cc|cc|cc}
        \hline
        \multirow{2}{*}{Method} & \multicolumn{2}{c|}{Full} &  \multicolumn{2}{c|}{Non-overlap} & \multicolumn{2}{c}{Rephrased} \\
         & $\mathcal{J}\&\mathcal{F}$ & Flip rate ($\uparrow$) & $\mathcal{J}\&\mathcal{F}$ & Flip rate ($\uparrow$) & $\mathcal{J}\&\mathcal{F}$ & Flip rate ($\uparrow$) \\
        \hline
        EEMC~\citep{wang2024refavs} & 29.1 $\pm$ 7.0 & 0.0 $\pm$ 0.0 & 28.2 $\pm$ 8.6 & 0.0 $\pm$ 0.0 & 27.5 $\pm$ 4.4 & 0.0 $\pm$ 0.0\\
        OISA-1B~\citep{ying_towards_2025} & 39.4 $\pm$ 3.3 & 0.0 $\pm$ 0.0 & 41.4 $\pm$ 2.8 & 0.0 $\pm$ 0.0 & 33.7 $\pm$ 5.1 & 4.1 $\pm$ 6.0 \\
        TGS-Agent~\citep{zhou_think_2025} & 34.3 $\pm$ 5.6 & 1.2 $\pm$ 2.5 & 34.9 $\pm$ 7.2 & 0.0 $\pm$ 0.0 & 37.8 $\pm$ 6.1 & 8.2 $\pm$ 12.9 \\
        SimToken~\citep{jin_simtoken_2025} & 42.5 $\pm$ 7.7 & 3.6 $\pm$ 3.7 & 43.6 $\pm$ 11.1 & 6.1 $\pm$ 5.6 & 43.5 $\pm$ 10.6 & 8.2 $\pm$ 8.1 \\
        MISA & 50.2 $\pm$ 6.5 & 15.7 $\pm$ 9.0 & 51.5 $\pm$ 9.9 & 18.4 $\pm$ 15.3 & 50.7 $\pm$ 6.0 & 14.3 $\pm$ 9.5 \\
        \rowcolor{lightblue}
        MISA $+$ CATI & \textbf{66.1} $\pm$ 10.2 & \textbf{47.0} $\pm$ 22.2 & \textbf{65.0} $\pm$ 15.5 & \textbf{51.0} $\pm$ 34.5 & \textbf{63.1} $\pm$ 5.6 & \textbf{38.8} $\pm$ 9.3 \\
        \hline
    \end{tabular}
    }
\end{table}

\paragraph{Counterfactual paired testing.}
\label{sec:cp}
The subsets of C-Ref-AVSBench separate expressions by the modality they require, but accuracy measured under the audio each sample is already paired with cannot establish that a prediction responds to the audio: the visual-text baseline reaches $77.6$ $\mathcal{J}\&\mathcal{F}$ on the Audio-Centric subset (Table~\ref{tab:res_refavsclean}), so part of that subset remains solvable from vision and text. We therefore construct a counterfactual paired test set, holding the visual frames and the referring attribute fixed and manipulating the audio so that the correct target becomes a different object in the same video. The set is built from held-out material and a different separation front-end, described in Appendix~\ref{app:cfset}, and retains $10$ videos and $83$ pairs ($166$ samples). A pair counts as flipped only when both of its members are resolved to their own target ($\mathcal{J} > 0.5$), so a model that returns the same object regardless of the audio has a flip rate of zero however accurate it is on either member alone.
 
Table~\ref{tab:counterfactual_testing} reports the full set together with two controls. Non-overlap
restricts it to the six videos whose source YouTube ID occurs in no training clip, so a flip
cannot rest on a memorized scene. Rephrased replaces the expressions with the paraphrases of Table~\ref{tab:rephrased_exp} while leaving the audio unchanged, so a flip cannot rest on an expression template seen during training. On the full set, existing methods reach $29.1$--$42.5$ $\mathcal{J}\&\mathcal{F}$ while flipping on at most $3.6\%$ of pairs, the signature of a prediction formed largely independently of the audio. MISA flips on $15.7\%$, and CATI raises this to $47.0\%$. Both controls preserve the ordering: on the non-overlapping videos CATI flips on $51.0\%$ against $18.4\%$ for MISA, and under rephrased expressions on $38.8\%$ against $14.3\%$, while every existing method stays below $10\%$ throughout. The intervals on absolute rates are wide at this sample size, $\pm 22.2$ for MISA + CATI on the full set and $\pm 34.5$ on the six non-overlapping videos. The separation pipeline and the rephrased expressions differ from those used in training, but the manipulation operators do not, so part of a flip may follow from manipulation-specific cues.

\paragraph{Audio perturbation testing.} 
The paired test asks whether a prediction follows the content of the audio. A second and
weaker question is whether a model registers the audio at all, which test-time perturbation
answers on the Audio-Centric subset, following the negative-audio protocol of
\citet{li_audio-visual_2025}. \textbf{Audio-Silent} replaces the waveform with zeros; \textbf{Audio-Swap} replaces it with the track of a video whose object categories are absent from the scene. Sensitivity is computed per sample as the difference from the original condition and then averaged. Under silent input no object is sounding, so for an expression such as ``the
loudest sounding object'' a rejection is the correct output, and the rejection rate is reported alongside segmentation accuracy.
 
Under silent input MISA + CATI rejects $100\%$ of Audio-Centric queries, while MISA rejects
none and the remaining methods have no rejection mechanism. MISA + CATI's $16.3$ $\mathcal{J}\&\mathcal{F}$ follows from scoring rejections as empty masks against the original ground truth. The same rule also fires on expressions that do not require audio, which Appendix~\ref{ref:limitation} examines; all results reported elsewhere use the original audio, where the model does not reject. Apart from TGS-Agent ($15.1$), every existing method changes by less than $6$ $\mathcal{J}\&\mathcal{F}$ under either perturbation, so little of their Audio-Centric score depends on what the audio contains.

Under swapped audio the referenced categories are absent from the scene, so the expression has no valid referent and the condition has no well-defined ground truth. MISA + CATI rejects none of these queries and returns $72.4$ $\mathcal{J}\&\mathcal{F}$ on the visually plausible object: the rejection mechanism responds to the presence of acoustic evidence rather than to its agreement with the scene. A change under either perturbation therefore shows that a model registers the absence or incongruence of acoustic evidence, which is necessary for audio grounding without being sufficient for it; the paired test above is what separates the two.

\begin{table}[!tb]
    \caption{\textbf{Audio perturbation testing.} Sensitivity is the
     per-sample difference from the Original condition, averaged.
     Rej. rate is the fraction of queries answered with a rejection
     response; the baselines have no rejection mechanism. The perturbed $\mathcal{J}\&\mathcal{F}$ columns are reported for transparency.}
    \label{tab:audio_perturbation}
    \centering
    \resizebox{\textwidth}{!}
    {
    \begin{tabular}{l||c|ccc|ccc}
        \hline
        \multirow{2}{*}{Method} & \multicolumn{1}{c|}{Original} &  \multicolumn{3}{c|}{Audio-Silent} & \multicolumn{3}{c}{Audio-Swap} \\
         & $\mathcal{J}\&\mathcal{F}$ ($\uparrow$) & $\mathcal{J}\&\mathcal{F}$ & Sensitivity ($\uparrow$) & Rej. rate & $\mathcal{J}\&\mathcal{F}$ & Sensitivity ($\uparrow$) & Rej. rate \\
        \hline
        EEMC~\citep{wang2024refavs} & 56.5 $\pm$ 6.3 & 53.7 $\pm$ 6.6 & 2.8 $\pm$ 2.2 & - & 52.0 $\pm$ 6.6 & 4.5 $\pm$ 2.5 & - \\
        OISA-1B~\citep{ying_towards_2025} & 69.1 $\pm$ 5.3 & 67.7 $\pm$ 5.4 & 1.3 $\pm$ 2.8 & - & 66.8 $\pm$ 5.7 & 2.3 $\pm$ 2.8 & - \\
        TGS-Agent~\citep{zhou_think_2025} & 67.8 $\pm$ 4.3 & 52.8 $\pm$ 7.0 & 15.1 $\pm$ 6.3 & - & 66.7 $\pm$ 5.9 & 1.2 $\pm$ 5.5 & - \\
        SimToken~\citep{jin_simtoken_2025} & 73.0 $\pm$ 5.6 & 71.9 $\pm$ 6.0 & 1.1 $\pm$ 3.3 & - & 71.2 $\pm$ 5.7 & 1.8 $\pm$ 2.8 & - \\
        MISA & 81.7 $\pm$ 4.7 & 78.6 $\pm$ 4.8 & 3.1 $\pm$ 2.4 & 0.0 & 76.0 $\pm$ 5.2 & 5.6 $\pm$ 3.3 & 0.0 \\
        \rowcolor{lightblue}
        MISA $+$ CATI & 86.4 $\pm$ 3.7 & 16.3 $\pm$ 3.2 & \textbf{70.1 $\pm$ 5.0} & 100.0 & 72.4 $\pm$ 5.2 & \textbf{14.0 $\pm$ 4.4} & 0.0 \\
        \hline
    \end{tabular}
    }
\end{table}

\section{Conclusions}
\label{sec:conclusions}
This paper investigates a fundamental limitation of Ref-AVS, where models often exploit spurious visual-text correlations instead of grounding their predictions in acoustic evidence when audio is required. To address this challenge, we propose \textbf{CATI}, a counterfactual data-centric augmentation framework that generates intervention-inspired audio-text supervision under a fixed visual context, together with MISA, an audio-conditioned MLLM-based segmentation framework built on a dedicated audio encoder for improved audio grounding. Furthermore, we introduce \textbf{C-Ref-AVSBench}, a modality-aware evaluation protocol that separates Audio-Centric, AV-Grounded, and Visual-Centric expressions, revealing that conventional aggregate Ref-AVS metrics can overestimate multimodal reasoning by masking weak audio grounding behind strong visual-text performance.

Extensive experiments on Ref-AVSBench, C-Ref-AVSBench, and cross-dataset evaluations, together with comprehensive ablation studies and comparisons against conventional data-centric augmentation strategies, consistently support our central hypothesis that the proposed framework improves audio grounding rather than merely increasing data diversity or benefiting from architectural changes. In particular, CATI substantially improves Audio-Centric performance while preserving performance on AV-Grounded and Visual-Centric scenarios. We note that the effectiveness of CATI is bounded by the quality of current audio source-separation tools and the presence of concurrent separable sources; we discuss these scope conditions and directions for future work in Appendix~\ref{ref:limitation}. We hope this work encourages future Ref-AVS research to evaluate not only segmentation accuracy, but also whether multimodal models reliably utilize the appropriate modality required by the referring expression.

\subsection*{Acknowledgments}

This work was supported by the National Science and Technology Council (NSTC), Taiwan, under Grant NSTC-115-2634-F-A49-011-, Grant NSTC-115-2634-F-A49-010-, Grant NSTC-115-2628-E-A49-024-. The first author sincerely thanks his advisors for their invaluable guidance and support throughout this research. We also appreciate the constructive feedback and insights from everyone who reviewed this work, which greatly helped refine and improve the manuscript.

\bibliography{audio_awareness_ref_avs}

@misc{ying_towards_2025,
	title = {Towards {Omnimodal} {Expressions} and {Reasoning} in {Referring} {Audio}-{Visual} {Segmentation}},
	url = {http://arxiv.org/abs/2507.22886},
	doi = {10.48550/arXiv.2507.22886},
	urldate = {2025-09-02},
	publisher = {arXiv},
	author = {Ying, Kaining and Ding, Henghui and Jie, Guangquan and Jiang, Yu-Gang},
	month = jul,
	year = {2025},
	note = {arXiv:2507.22886 [cs]
version: 2},
}

@inproceedings{du_crab_2025,
	title = {Crab: {A} {Unified} {Audio}-{Visual} {Scene} {Understanding} {Model} with {Explicit} {Cooperation}},
	shorttitle = {Crab},
	url = {https://openaccess.thecvf.com/content/CVPR2025/html/Du_Crab_A_Unified_Audio-Visual_Scene_Understanding_Model_with_Explicit_Cooperation_CVPR_2025_paper.html},
	language = {en},
	urldate = {2025-09-02},
	author = {Du, Henghui and Li, Guangyao and Zhou, Chang and Zhang, Chunjie and Zhao, Alan and Hu, Di},
	year = {2025},
	pages = {18804--18814},
}

@inproceedings{wang_sam2-love_2025,
	title = {{SAM2}-{LOVE}: {Segment} {Anything} {Model} 2 in {Language}-aided {Audio}-{Visual} {Scenes}},
	shorttitle = {{SAM2}-{LOVE}},
	url = {https://openaccess.thecvf.com/content/CVPR2025/html/Wang_SAM2-LOVE_Segment_Anything_Model_2_in_Language-aided_Audio-Visual_Scenes_CVPR_2025_paper.html},
	language = {en},
	urldate = {2025-09-02},
	author = {Wang, Yuji and Xu, Haoran and Liu, Yong and Li, Jiaze and Tang, Yansong},
	year = {2025},
	pages = {28932--28941},
}

@inproceedings{radman_tsam_2025,
	title = {{TSAM}: {Temporal} {SAM} {Augmented} with {Multimodal} {Prompts} for {Referring} {Audio}-{Visual} {Segmentation}},
	shorttitle = {{TSAM}},
	url = {https://openaccess.thecvf.com/content/CVPR2025/html/Radman_TSAM_Temporal_SAM_Augmented_with_Multimodal_Prompts_for_Referring_Audio-Visual_CVPR_2025_paper.html},
	language = {en},
	urldate = {2025-09-02},
	author = {Radman, Abduljalil and Laaksonen, Jorma},
	year = {2025},
	pages = {23947--23956},
}

@misc{liu_auralsam2_2025,
	title = {{AuralSAM2}: {Enabling} {SAM2} {Hear} {Through} {Pyramid} {Audio}-{Visual} {Feature} {Prompting}},
	shorttitle = {{AuralSAM2}},
	url = {http://arxiv.org/abs/2506.01015},
	doi = {10.48550/arXiv.2506.01015},
	urldate = {2025-09-02},
	publisher = {arXiv},
	author = {Liu, Yuyuan and Chen, Yuanhong and Wang, Chong and Han, Junlin and Wu, Junde and Peng, Can and Chen, Jingkun and Tian, Yu and Carneiro, Gustavo},
	month = jun,
	year = {2025},
	note = {arXiv:2506.01015 [cs]},
}

@misc{zhong_omni-r1_2025,
	title = {Omni-{R1}: {Reinforcement} {Learning} for {Omnimodal} {Reasoning} via {Two}-{System} {Collaboration}},
	shorttitle = {Omni-{R1}},
	url = {http://arxiv.org/abs/2505.20256},
	doi = {10.48550/arXiv.2505.20256},
	urldate = {2025-09-02},
	publisher = {arXiv},
	author = {Zhong, Hao and Zhu, Muzhi and Du, Zongze and Huang, Zheng and Zhao, Canyu and Liu, Mingyu and Wang, Wen and Chen, Hao and Shen, Chunhua},
	month = may,
	year = {2025},
	note = {arXiv:2505.20256 [cs]},
}

@misc{zhou_think_2025,
	title = {Think {Before} {You} {Segment}: {An} {Object}-aware {Reasoning} {Agent} for {Referring} {Audio}-{Visual} {Segmentation}},
	shorttitle = {Think {Before} {You} {Segment}},
	url = {http://arxiv.org/abs/2508.04418},
	doi = {10.48550/arXiv.2508.04418},
	urldate = {2025-09-02},
	publisher = {arXiv},
	author = {Zhou, Jinxing and Zhou, Yanghao and Han, Mingfei and Wang, Tong and Chang, Xiaojun and Cholakkal, Hisham and Anwer, Rao Muhammad},
	month = aug,
	year = {2025},
	note = {arXiv:2508.04418 [cs]},
}

@misc{luo_aurora_2025,
	title = {{AURORA}: {Augmented} {Understanding} via {Structured} {Reasoning} and {Reinforcement} {Learning} for {Reference} {Audio}-{Visual} {Segmentation}},
	shorttitle = {{AURORA}},
	url = {http://arxiv.org/abs/2508.02149},
	doi = {10.48550/arXiv.2508.02149},
	urldate = {2025-09-02},
	publisher = {arXiv},
	author = {Luo, Ziyang and Liu, Nian and Khan, Fahad Shahbaz and Han, Junwei},
	month = aug,
	year = {2025},
	note = {arXiv:2508.02149 [cs]
version: 1},
}

@inproceedings{zhou_audiovisual_2022,
	address = {Cham},
	title = {Audio–{Visual} {Segmentation}},
	isbn = {978-3-031-19836-6},
	doi = {10.1007/978-3-031-19836-6_22},
	language = {en},
	booktitle = {Computer {Vision} – {ECCV} 2022},
	publisher = {Springer Nature Switzerland},
	author = {Zhou, Jinxing and Wang, Jianyuan and Zhang, Jiayi and Sun, Weixuan and Zhang, Jing and Birchfield, Stan and Guo, Dan and Kong, Lingpeng and Wang, Meng and Zhong, Yiran},
	editor = {Avidan, Shai and Brostow, Gabriel and Cissé, Moustapha and Farinella, Giovanni Maria and Hassner, Tal},
	year = {2022},
	pages = {386--403},
}

@article{wang2024refavs,
  title={Ref-AVS: Refer and Segment Objects in Audio-Visual Scenes},
  author={Wang, Yaoting and Sun, Peiwen and Zhou, Dongzhan and Li, Guangyao and Zhang, Honggang and Hu, Di},
  journal={IEEE European Conference on Computer Vision (ECCV)},
  year={2024},
}

@misc{yuan_sa2va_2025,
	title = {{Sa2VA}: {Marrying} {SAM2} with {LLaVA} for {Dense} {Grounded} {Understanding} of {Images} and {Videos}},
	shorttitle = {{Sa2VA}},
	url = {http://arxiv.org/abs/2501.04001},
	doi = {10.48550/arXiv.2501.04001},
	urldate = {2025-09-02},
	publisher = {arXiv},
	author = {Yuan, Haobo and Li, Xiangtai and Zhang, Tao and Huang, Zilong and Xu, Shilin and Ji, Shunping and Tong, Yunhai and Qi, Lu and Feng, Jiashi and Yang, Ming-Hsuan},
	month = feb,
	year = {2025},
	note = {arXiv:2501.04001 [cs]},
}

@inproceedings{chen_beats_2023,
	title = {{BEATs}: {Audio} {Pre}-{Training} with {Acoustic} {Tokenizers}},
	shorttitle = {{BEATs}},
	url = {https://proceedings.mlr.press/v202/chen23ag.html},
	language = {en},
	urldate = {2025-09-02},
	booktitle = {Proceedings of the 40th {International} {Conference} on {Machine} {Learning}},
	publisher = {PMLR},
	author = {Chen, Sanyuan and Wu, Yu and Wang, Chengyi and Liu, Shujie and Tompkins, Daniel and Chen, Zhuo and Che, Wanxiang and Yu, Xiangzhan and Wei, Furu},
	month = jul,
	year = {2023},
	note = {ISSN: 2640-3498},
	pages = {5178--5193},
}

@inproceedings{radford_robust_2023,
	address = {Honolulu, Hawaii, USA},
	series = {{ICML}'23},
	title = {Robust speech recognition via large-scale weak supervision},
	volume = {202},
	urldate = {2025-09-02},
	booktitle = {Proceedings of the 40th {International} {Conference} on {Machine} {Learning}},
	publisher = {JMLR.org},
	author = {Radford, Alec and Kim, Jong Wook and Xu, Tao and Brockman, Greg and McLeavey, Christine and Sutskever, Ilya},
	year = {2023},
	pages = {28492--28518},
}

@misc{ravi_sam_2024,
	title = {{SAM} 2: {Segment} {Anything} in {Images} and {Videos}},
	shorttitle = {{SAM} 2},
	url = {http://arxiv.org/abs/2408.00714},
	doi = {10.48550/arXiv.2408.00714},
	urldate = {2025-09-02},
	publisher = {arXiv},
	author = {Ravi, Nikhila and Gabeur, Valentin and Hu, Yuan-Ting and Hu, Ronghang and Ryali, Chaitanya and Ma, Tengyu and Khedr, Haitham and Rädle, Roman and Rolland, Chloe and Gustafson, Laura and Mintun, Eric and Pan, Junting and Alwala, Kalyan Vasudev and Carion, Nicolas and Wu, Chao-Yuan and Girshick, Ross and Dollár, Piotr and Feichtenhofer, Christoph},
	month = oct,
	year = {2024},
	note = {arXiv:2408.00714 [cs]},
}

@misc{kirillov_segment_2023,
	title = {Segment {Anything}},
	url = {http://arxiv.org/abs/2304.02643},
	doi = {10.48550/arXiv.2304.02643},
	urldate = {2025-09-02},
	publisher = {arXiv},
	author = {Kirillov, Alexander and Mintun, Eric and Ravi, Nikhila and Mao, Hanzi and Rolland, Chloe and Gustafson, Laura and Xiao, Tete and Whitehead, Spencer and Berg, Alexander C. and Lo, Wan-Yen and Dollár, Piotr and Girshick, Ross},
	month = apr,
	year = {2023},
	note = {arXiv:2304.02643 [cs]},
}

@misc{rouard_hybrid_2022,
	title = {Hybrid {Transformers} for {Music} {Source} {Separation}},
	url = {http://arxiv.org/abs/2211.08553},
	doi = {10.48550/arXiv.2211.08553},
	urldate = {2025-09-02},
	publisher = {arXiv},
	author = {Rouard, Simon and Massa, Francisco and Défossez, Alexandre},
	month = nov,
	year = {2022},
	note = {arXiv:2211.08553 [eess]},
}

@inproceedings{zhao_sound_2019,
	title = {The {Sound} of {Motions}},
	url = {https://openaccess.thecvf.com/content_ICCV_2019/html/Zhao_The_Sound_of_Motions_ICCV_2019_paper.html},
	urldate = {2025-09-02},
	author = {Zhao, Hang and Gan, Chuang and Ma, Wei-Chiu and Torralba, Antonio},
	year = {2019},
	pages = {1735--1744},
}

@inproceedings{yan_visa_2024,
	address = {Berlin, Heidelberg},
	title = {{VISA}: {Reasoning} {Video} {Object} {Segmentation} via {Large} {Language} {Models}},
	isbn = {978-3-031-72632-3},
	shorttitle = {{VISA}},
	url = {https://doi.org/10.1007/978-3-031-72633-0_6},
	doi = {10.1007/978-3-031-72633-0_6},
	urldate = {2025-09-02},
	booktitle = {Computer {Vision} – {ECCV} 2024: 18th {European} {Conference}, {Milan}, {Italy}, {September} 29–{October} 4, 2024, {Proceedings}, {Part} {XV}},
	publisher = {Springer-Verlag},
	author = {Yan, Cilin and Wang, Haochen and Yan, Shilin and Jiang, Xiaolong and Hu, Yao and Kang, Guoliang and Xie, Weidi and Gavves, Efstratios},
	year = {2024},
	pages = {98--115},
}

@misc{cheng_videollama_2024,
	title = {{VideoLLaMA} 2: {Advancing} {Spatial}-{Temporal} {Modeling} and {Audio} {Understanding} in {Video}-{LLMs}},
	shorttitle = {{VideoLLaMA} 2},
	url = {http://arxiv.org/abs/2406.07476},
	doi = {10.48550/arXiv.2406.07476},
	urldate = {2025-09-02},
	publisher = {arXiv},
	author = {Cheng, Zesen and Leng, Sicong and Zhang, Hang and Xin, Yifei and Li, Xin and Chen, Guanzheng and Zhu, Yongxin and Zhang, Wenqi and Luo, Ziyang and Zhao, Deli and Bing, Lidong},
	month = oct,
	year = {2024},
	note = {arXiv:2406.07476 [cs]},
}

@inproceedings{li_learning_2022,
	address = {New Orleans, LA, USA},
	title = {Learning to {Answer} {Questions} in {Dynamic} {Audio}-{Visual} {Scenarios}},
	copyright = {https://doi.org/10.15223/policy-029},
	isbn = {978-1-6654-6946-3},
	url = {https://ieeexplore.ieee.org/document/9879157/},
	doi = {10.1109/CVPR52688.2022.01852},
	language = {en},
	urldate = {2025-09-02},
	booktitle = {2022 {IEEE}/{CVF} {Conference} on {Computer} {Vision} and {Pattern} {Recognition} ({CVPR})},
	publisher = {IEEE},
	author = {Li, Guangyao and Wei, Yake and Tian, Yapeng and Xu, Chenliang and Wen, Ji-Rong and Hu, Di},
	month = jun,
	year = {2022},
	pages = {19086--19096},
}

@inproceedings{kim_audiocaps_2019,
	address = {Minneapolis, Minnesota},
	title = {{AudioCaps}: {Generating} {Captions} for {Audios} in {The} {Wild}},
	shorttitle = {{AudioCaps}},
	url = {https://aclanthology.org/N19-1011/},
	doi = {10.18653/v1/N19-1011},
	urldate = {2025-09-02},
	booktitle = {Proceedings of the 2019 {Conference} of the {North} {American} {Chapter} of the {Association} for {Computational} {Linguistics}: {Human} {Language} {Technologies}, {Volume} 1 ({Long} and {Short} {Papers})},
	publisher = {Association for Computational Linguistics},
	author = {Kim, Chris Dongjoo and Kim, Byeongchang and Lee, Hyunmin and Kim, Gunhee},
	editor = {Burstein, Jill and Doran, Christy and Solorio, Thamar},
	month = jun,
	year = {2019},
	pages = {119--132},
}

@misc{liu_music_2023,
	title = {Music {Understanding} {LLaMA}: {Advancing} {Text}-to-{Music} {Generation} with {Question} {Answering} and {Captioning}},
	shorttitle = {Music {Understanding} {LLaMA}},
	url = {http://arxiv.org/abs/2308.11276},
	doi = {10.48550/arXiv.2308.11276},
	urldate = {2025-09-02},
	publisher = {arXiv},
	author = {Liu, Shansong and Hussain, Atin Sakkeer and Sun, Chenshuo and Shan, Ying},
	month = aug,
	year = {2023},
	note = {arXiv:2308.11276 [cs]},
}

@inproceedings{hu_lora_2021,
	title = {{LoRA}: {Low}-{Rank} {Adaptation} of {Large} {Language} {Models}},
	shorttitle = {{LoRA}},
	url = {https://openreview.net/forum?id=nZeVKeeFYf9},
	language = {en},
	urldate = {2025-09-02},
	author = {Hu, Edward J. and Shen, Yelong and Wallis, Phillip and Allen-Zhu, Zeyuan and Li, Yuanzhi and Wang, Shean and Wang, Lu and Chen, Weizhu},
	month = oct,
	year = {2021},
}

@inproceedings{cheng_masked-attention_2022,
	address = {New Orleans, LA, USA},
	title = {Masked-attention {Mask} {Transformer} for {Universal} {Image} {Segmentation}},
	copyright = {https://doi.org/10.15223/policy-029},
	isbn = {978-1-6654-6946-3},
	url = {https://ieeexplore.ieee.org/document/9878483/},
	doi = {10.1109/CVPR52688.2022.00135},
	language = {en},
	urldate = {2025-09-02},
	booktitle = {2022 {IEEE}/{CVF} {Conference} on {Computer} {Vision} and {Pattern} {Recognition} ({CVPR})},
	publisher = {IEEE},
	author = {Cheng, Bowen and Misra, Ishan and Schwing, Alexander G. and Kirillov, Alexander and Girdhar, Rohit},
	month = jun,
	year = {2022},
	pages = {1280--1289},
}

@misc{mcfee_librosalibrosa_2025,
	title = {librosa/librosa: 0.11.0},
	shorttitle = {librosa/librosa},
	url = {https://zenodo.org/records/15006942},
	urldate = {2025-09-02},
	publisher = {Zenodo},
	author = {McFee, Brian and McVicar, Matt and Faronbi, Daniel and Roman, Iran and Gover, Matan and Balke, Stefan and Seyfarth, Scott and Malek, Ayoub and Raffel, Colin and Lostanlen, Vincent and Niekirk, Benjamin van and Lee, Dana and Cwitkowitz, Frank and Zalkow, Frank and Nieto, Oriol and Ellis, Dan and Mason, Jack and Lee, Kyungyun and Steers, Bea and Halvachs, Emily and Thomé, Carl and Robert-Stöter, Fabian and Bittner, Rachel and Wei, Ziyao and Weiss, Adam and Battenberg, Eric and Choi, Keunwoo and Yamamoto, Ryuichi and Carr, C. J. and Metsai, Alex and Sullivan, Stefan and Friesch, Pius and Krishnakumar, Asmitha and Hidaka, Shunsuke and Kowalik, Steve and Keller, Fabian and Mazur, Dan and Chabot-Leclerc, Alexandre and Hawthorne, Curtis and Ramaprasad, Chandrashekhar and Keum, Myungchul and Gomez, Juanita and Monroe, Will and Morozov, Viktor Andreevitch and Eliasi, Kian and nullmightybofo and Biberstein, Paul and Sergin, N. Dorukhan and Hennequin, Romain and Naktinis, Rimvydas and beantowel and Kim, Taewoon and Åsen, Jon Petter and Lim, Joon and Malins, Alex and Hereñú, Darío and Struijk, Stef van der and Nickel, Lorenz and Wu, Jackie and Wang, Zhen and Gates, Tim and Vollrath, Matt and Sarroff, Andy and Xiao-Ming and Porter, Alastair and Kranzler, Seth and Voodoohop and Gangi, Mattia Di and Jinoz, Helmi and Guerrero, Connor and Mazhar, Abduttayyeb and toddrme2178 and Baratz, Zvi and Kostin, Anton and Zhuang, Xinlu and Lo, Cash TingHin and Campr, Pavel and Semeniuc, Eric and Biswal, Monsij and Moura, Shayenne and Brossier, Paul and Lee, Hojin and Pimenta, Waldir and Åsen, Jon Petter and Hyun, Shin and S, Iliya and Rabinovich, Eugene and Lei, Geo and Guo, Jize and Skelton, Phillip S. M. and Pitkin, Matt and Mishra, Anmol and Chaunin, Slava and BenedictSt and VanRavenswaay, Scott and Südholt, David},
	month = mar,
	year = {2025},
	doi = {10.5281/zenodo.15006942},
}

@misc{li_audio-visual_2025,
	title = {Do {Audio}-{Visual} {Segmentation} {Models} {Truly} {Segment} {Sounding} {Objects}?},
	url = {http://arxiv.org/abs/2502.00358},
	doi = {10.48550/arXiv.2502.00358},
	urldate = {2025-09-02},
	publisher = {arXiv},
	author = {Li, Jia and Zhao, Wenjie and Huang, Ziru and Guo, Yunhui and Tian, Yapeng},
	month = feb,
	year = {2025},
	note = {arXiv:2502.00358 [cs]},
}

@inproceedings{chen_unraveling_2024,
	address = {Seattle, WA, USA},
	title = {Unraveling {Instance} {Associations}: {A} {Closer} {Look} for {Audio}-{Visual} {Segmentation}},
	copyright = {https://doi.org/10.15223/policy-029},
	isbn = {979-8-3503-5300-6},
	shorttitle = {Unraveling {Instance} {Associations}},
	url = {https://ieeexplore.ieee.org/document/10657043/},
	doi = {10.1109/CVPR52733.2024.02502},
	language = {en},
	urldate = {2025-09-02},
	booktitle = {2024 {IEEE}/{CVF} {Conference} on {Computer} {Vision} and {Pattern} {Recognition} ({CVPR})},
	publisher = {IEEE},
	author = {Chen, Yuanhong and Liu, Yuyuan and Wang, Hu and Liu, Fengbei and Wang, Chong and Frazer, Helen and Carneiro, Gustavo},
	month = jun,
	year = {2024},
	pages = {26487--26497},
}

@misc{qwen_qwen25_2025,
	title = {Qwen2.5 {Technical} {Report}},
	url = {http://arxiv.org/abs/2412.15115},
	doi = {10.48550/arXiv.2412.15115},
	urldate = {2025-09-02},
	publisher = {arXiv},
	author = {Qwen and Yang, An and Yang, Baosong and Zhang, Beichen and Hui, Binyuan and Zheng, Bo and Yu, Bowen and Li, Chengyuan and Liu, Dayiheng and Huang, Fei and Wei, Haoran and Lin, Huan and Yang, Jian and Tu, Jianhong and Zhang, Jianwei and Yang, Jianxin and Yang, Jiaxi and Zhou, Jingren and Lin, Junyang and Dang, Kai and Lu, Keming and Bao, Keqin and Yang, Kexin and Yu, Le and Li, Mei and Xue, Mingfeng and Zhang, Pei and Zhu, Qin and Men, Rui and Lin, Runji and Li, Tianhao and Tang, Tianyi and Xia, Tingyu and Ren, Xingzhang and Ren, Xuancheng and Fan, Yang and Su, Yang and Zhang, Yichang and Wan, Yu and Liu, Yuqiong and Cui, Zeyu and Zhang, Zhenru and Qiu, Zihan},
	month = jan,
	year = {2025},
	note = {arXiv:2412.15115 [cs]},
}

@inproceedings{chen_internvl_2024,
	title = {{InternVL}: {Scaling} up {Vision} {Foundation} {Models} and {Aligning} for {Generic} {Visual}-{Linguistic} {Tasks}},
	shorttitle = {{InternVL}},
	url = {https://openaccess.thecvf.com/content/CVPR2024/html/Chen_InternVL_Scaling_up_Vision_Foundation_Models_and_Aligning_for_Generic_CVPR_2024_paper.html},
	language = {en},
	urldate = {2025-09-02},
	author = {Chen, Zhe and Wu, Jiannan and Wang, Wenhai and Su, Weijie and Chen, Guo and Xing, Sen and Zhong, Muyan and Zhang, Qinglong and Zhu, Xizhou and Lu, Lewei and Li, Bin and Luo, Ping and Lu, Tong and Qiao, Yu and Dai, Jifeng},
	year = {2024},
	pages = {24185--24198},
}

@misc{zhou_audio-visual_2023,
	title = {Audio-{Visual} {Segmentation} with {Semantics}},
	url = {http://arxiv.org/abs/2301.13190},
	doi = {10.48550/arXiv.2301.13190},
	urldate = {2025-09-02},
	publisher = {arXiv},
	author = {Zhou, Jinxing and Shen, Xuyang and Wang, Jianyuan and Zhang, Jiayi and Sun, Weixuan and Zhang, Jing and Birchfield, Stan and Guo, Dan and Kong, Lingpeng and Wang, Meng and Zhong, Yiran},
	month = jan,
	year = {2023},
	note = {arXiv:2301.13190 [cs]},
}

@inproceedings{li_mert_2023,
	title = {{MERT}: {Acoustic} {Music} {Understanding} {Model} with {Large}-{Scale} {Self}-supervised {Training}},
	shorttitle = {{MERT}},
	url = {https://openreview.net/forum?id=w3YZ9MSlBu},
	language = {en},
	urldate = {2025-09-11},
	author = {Li, Yizhi and Yuan, Ruibin and Zhang, Ge and Ma, Yinghao and Chen, Xingran and Yin, Hanzhi and Xiao, Chenghao and Lin, Chenghua and Ragni, Anton and Benetos, Emmanouil and Gyenge, Norbert and Dannenberg, Roger and Liu, Ruibo and Chen, Wenhu and Xia, Gus and Shi, Yemin and Huang, Wenhao and Wang, Zili and Guo, Yike and Fu, Jie},
	month = oct,
	year = {2023},
}

@inproceedings{cheng_omnisep_2024,
	title = {{OmniSep}: {Unified} {Omni}-{Modality} {Sound} {Separation} with {Query}-{Mixup}},
	shorttitle = {{OmniSep}},
	url = {https://openreview.net/forum?id=DkzZ1ooc7q},
	language = {en},
	urldate = {2025-09-11},
	author = {Cheng, Xize and Zheng, Siqi and Wang, Zehan and Fang, Minghui and Zhang, Ziang and Huang, Rongjie and Ji, Shengpeng and Zuo, Jialong and Jin, Tao and Zhao, Zhou},
	month = oct,
	year = {2024},
}

@misc{xu_qwen25-omni_2025,
	title = {Qwen2.5-{Omni} {Technical} {Report}},
	url = {http://arxiv.org/abs/2503.20215},
	doi = {10.48550/arXiv.2503.20215},
	urldate = {2025-09-15},
	publisher = {arXiv},
	author = {Xu, Jin and Guo, Zhifang and He, Jinzheng and Hu, Hangrui and He, Ting and Bai, Shuai and Chen, Keqin and Wang, Jialin and Fan, Yang and Dang, Kai and Zhang, Bin and Wang, Xiong and Chu, Yunfei and Lin, Junyang},
	month = mar,
	year = {2025},
	note = {arXiv:2503.20215 [cs]},
}

@inproceedings{wei_chain--thought_2022,
	title = {Chain-of-{Thought} {Prompting} {Elicits} {Reasoning} in {Large} {Language} {Models}},
	volume = {35},
	url = {https://proceedings.neurips.cc/paper_files/paper/2022/file/9d5609613524ecf4f15af0f7b31abca4-Paper-Conference.pdf},
	booktitle = {Advances in {Neural} {Information} {Processing} {Systems}},
	publisher = {Curran Associates, Inc.},
	author = {Wei, Jason and Wang, Xuezhi and Schuurmans, Dale and Bosma, Maarten and ichter, brian and Xia, Fei and Chi, Ed and Le, Quoc V and Zhou, Denny},
	editor = {Koyejo, S. and Mohamed, S. and Agarwal, A. and Belgrave, D. and Cho, K. and Oh, A.},
	year = {2022},
	pages = {24824--24837},
}

@misc{wang_comprehensive_2025,
	title = {A {Comprehensive} {Survey} on {Data} {Augmentation}},
	url = {http://arxiv.org/abs/2405.09591},
	doi = {10.48550/arXiv.2405.09591},
	urldate = {2025-09-15},
	publisher = {arXiv},
	author = {Wang, Zaitian and Wang, Pengfei and Liu, Kunpeng and Wang, Pengyang and Fu, Yanjie and Lu, Chang-Tien and Aggarwal, Charu C. and Pei, Jian and Zhou, Yuanchun},
	month = may,
	year = {2025},
	note = {arXiv:2405.09591 [cs]},
}

@misc{ding_multimodal_2025,
	title = {Multimodal {Referring} {Segmentation}: {A} {Survey}},
	shorttitle = {Multimodal {Referring} {Segmentation}},
	url = {http://arxiv.org/abs/2508.00265},
	doi = {10.48550/arXiv.2508.00265},
	urldate = {2025-09-16},
	publisher = {arXiv},
	author = {Ding, Henghui and Tang, Song and He, Shuting and Liu, Chang and Wu, Zuxuan and Jiang, Yu-Gang},
	month = aug,
	year = {2025},
	note = {arXiv:2508.00265 [cs]},
}

@misc{liu_visual_2023,
	title = {Visual {Instruction} {Tuning}},
	url = {http://arxiv.org/abs/2304.08485},
	doi = {10.48550/arXiv.2304.08485},
	urldate = {2025-09-17},
	publisher = {arXiv},
	author = {Liu, Haotian and Li, Chunyuan and Wu, Qingyang and Lee, Yong Jae},
	month = dec,
	year = {2023},
	note = {arXiv:2304.08485 [cs]},
}

@inproceedings{chen_gigaspeech_2021,
	title = {{GigaSpeech}: {An} {Evolving}, {Multi}-{Domain} {ASR} {Corpus} with 10,000 {Hours} of {Transcribed} {Audio}},
	shorttitle = {{GigaSpeech}},
	url = {https://www.isca-archive.org/interspeech_2021/chen21o_interspeech.html},
	doi = {10.21437/Interspeech.2021-1965},
	language = {en},
	urldate = {2025-09-17},
	booktitle = {Interspeech 2021},
	publisher = {ISCA},
	author = {Chen, Guoguo and Chai, Shuzhou and Wang, Guan-Bo and Du, Jiayu and Zhang, Wei-Qiang and Weng, Chao and Su, Dan and Povey, Daniel and Trmal, Jan and Zhang, Junbo and Jin, Mingjie and Khudanpur, Sanjeev and Watanabe, Shinji and Zhao, Shuaijiang and Zou, Wei and Li, Xiangang and Yao, Xuchen and Wang, Yongqing and You, Zhao and Yan, Zhiyong},
	month = aug,
	year = {2021},
	pages = {3670--3674},
}

@incollection{leonardis_meerkat_2025,
	address = {Cham},
	title = {{MEERKAT}: {Audio}-{Visual} {Large} {Language} {Model} for {Grounding} in {Space} and {Time}},
	volume = {15122},
	isbn = {978-3-031-73038-2 978-3-031-73039-9},
	shorttitle = {{MEERKAT}},
	url = {https://link.springer.com/10.1007/978-3-031-73039-9_4},
	language = {en},
	urldate = {2025-09-17},
	booktitle = {Computer {Vision} – {ECCV} 2024},
	publisher = {Springer Nature Switzerland},
	author = {Chowdhury, Sanjoy and Nag, Sayan and Dasgupta, Subhrajyoti and Chen, Jun and Elhoseiny, Mohamed and Gao, Ruohan and Manocha, Dinesh},
	editor = {Leonardis, Aleš and Ricci, Elisa and Roth, Stefan and Russakovsky, Olga and Sattler, Torsten and Varol, Gül},
	year = {2025},
	doi = {10.1007/978-3-031-73039-9_4},
	note = {Series Title: Lecture Notes in Computer Science},
	pages = {52--70},
}

@inproceedings{lai_lisa_2024,
	address = {Seattle, WA, USA},
	title = {{LISA}: {Reasoning} {Segmentation} via {Large} {Language} {Model}},
	copyright = {https://doi.org/10.15223/policy-029},
	isbn = {979-8-3503-5300-6},
	shorttitle = {{LISA}},
	url = {https://ieeexplore.ieee.org/document/10658574/},
	doi = {10.1109/CVPR52733.2024.00915},
	language = {en},
	urldate = {2025-09-22},
	booktitle = {2024 {IEEE}/{CVF} {Conference} on {Computer} {Vision} and {Pattern} {Recognition} ({CVPR})},
	publisher = {IEEE},
	author = {Lai, Xin and Tian, Zhuotao and Chen, Yukang and Li, Yanwei and Yuan, Yuhui and Liu, Shu and Jia, Jiaya},
	month = jun,
	year = {2024},
	pages = {9579--9589},
}

@misc{jin_simtoken_2025,
	title = {{SimToken}: {A} {Simple} {Baseline} for {Referring} {Audio}-{Visual} {Segmentation}},
	shorttitle = {{SimToken}},
	url = {http://arxiv.org/abs/2509.17537},
	doi = {10.48550/arXiv.2509.17537},
	urldate = {2026-02-05},
	publisher = {arXiv},
	author = {Jin, Dian and Zhou, Yanghao and Zhou, Jinxing and Ma, Jiaqi and Guo, Ruohao and Guo, Dan},
	month = sep,
	year = {2025},
	note = {arXiv:2509.17537 [cs]},
}

@article{geirhos_shortcut_2020,
	title = {Shortcut {Learning} in {Deep} {Neural} {Networks}},
	volume = {2},
	issn = {2522-5839},
	url = {http://arxiv.org/abs/2004.07780},
	doi = {10.1038/s42256-020-00257-z},
	number = {11},
	urldate = {2026-02-05},
	journal = {Nature Machine Intelligence},
	author = {Geirhos, Robert and Jacobsen, Jörn-Henrik and Michaelis, Claudio and Zemel, Richard and Brendel, Wieland and Bethge, Matthias and Wichmann, Felix A.},
	month = nov,
	year = {2020},
	note = {arXiv:2004.07780 [cs]},
	pages = {665--673},
}

@misc{zheng_mllms_2025,
	title = {{MLLMs} are {Deeply} {Affected} by {Modality} {Bias}},
	url = {http://arxiv.org/abs/2505.18657},
	doi = {10.48550/arXiv.2505.18657},
	urldate = {2026-02-05},
	publisher = {arXiv},
	author = {Zheng, Xu and Liao, Chenfei and Fu, Yuqian and Lei, Kaiyu and Lyu, Yuanhuiyi and Jiang, Lutao and Ren, Bin and Chen, Jialei and Wang, Jiawen and Li, Chengxin and Zhang, Linfeng and Paudel, Danda Pani and Huang, Xuanjing and Jiang, Yu-Gang and Sebe, Nicu and Tao, Dacheng and Gool, Luc Van and Hu, Xuming},
	month = may,
	year = {2025},
	note = {arXiv:2505.18657 [cs]
version: 1},
}

@inproceedings{cadene_rubi_2019,
	title = {{RUBi}: {Reducing} {Unimodal} {Biases} for {Visual} {Question} {Answering}},
	volume = {32},
	shorttitle = {{RUBi}},
	url = {https://papers.nips.cc/paper_files/paper/2019/hash/51d92be1c60d1db1d2e5e7a07da55b26-Abstract.html},
	urldate = {2026-10-23},
	booktitle = {Advances in {Neural} {Information} {Processing} {Systems}},
	publisher = {Curran Associates, Inc.},
	author = {Cadene, Remi and Dancette, Corentin and Ben younes, Hedi and Cord, Matthieu and Parikh, Devi},
	year = {2019},
}

@inproceedings{niu_counterfactual_2021,
	title = {Counterfactual {VQA}: {A} {Cause}-{Effect} {Look} at {Language} {Bias}},
	shorttitle = {Counterfactual {VQA}},
	url = {https://openaccess.thecvf.com/content/CVPR2021/html/Niu_Counterfactual_VQA_A_Cause-Effect_Look_at_Language_Bias_CVPR_2021_paper.html},
	language = {en},
	urldate = {2026-10-23},
	author = {Niu, Yulei and Tang, Kaihua and Zhang, Hanwang and Lu, Zhiwu and Hua, Xian-Sheng and Wen, Ji-Rong},
	year = {2021},
	pages = {12700--12710},
}

@inproceedings{sapru_using_2022,
	title = {Using {Data} {Augmentation} and {Consistency} {Regularization} to {Improve} {Semi}-supervised {Speech} {Recognition}},
	url = {https://www.isca-archive.org/interspeech_2022/sapru22_interspeech.html},
	doi = {10.21437/Interspeech.2022-10462},
	language = {en},
	urldate = {2026-02-08},
	booktitle = {Interspeech 2022},
	publisher = {ISCA},
	author = {Sapru, Ashtosh},
	month = sep,
	year = {2022},
	pages = {5115--5119},
}

@misc{kaushik_learning_2020,
	title = {Learning the {Difference} that {Makes} a {Difference} with {Counterfactually}-{Augmented} {Data}},
	url = {http://arxiv.org/abs/1909.12434},
	doi = {10.48550/arXiv.1909.12434},
	urldate = {2026-02-08},
	publisher = {arXiv},
	author = {Kaushik, Divyansh and Hovy, Eduard and Lipton, Zachary C.},
	month = feb,
	year = {2020},
	note = {arXiv:1909.12434 [cs]},
}

@misc{wang_soloaudio_2025,
	title = {{SoloAudio}: {Target} {Sound} {Extraction} with {Language}-oriented {Audio} {Diffusion} {Transformer}},
	shorttitle = {{SoloAudio}},
	url = {http://arxiv.org/abs/2409.08425},
	doi = {10.48550/arXiv.2409.08425},
	urldate = {2026-02-11},
	publisher = {arXiv},
	author = {Wang, Helin and Hai, Jiarui and Lu, Yen-Ju and Thakkar, Karan and Elhilali, Mounya and Dehak, Najim},
	month = jan,
	year = {2025},
	note = {arXiv:2409.08425 [eess]},
}

@misc{shi_sam_2025,
	title = {{SAM} {Audio}: {Segment} {Anything} in {Audio}},
	shorttitle = {{SAM} {Audio}},
	url = {http://arxiv.org/abs/2512.18099},
	doi = {10.48550/arXiv.2512.18099},
	urldate = {2026-02-11},
	publisher = {arXiv},
	author = {Shi, Bowen and Tjandra, Andros and Hoffman, John and Wang, Helin and Wu, Yi-Chiao and Gao, Luya and Richter, Julius and Le, Matt and Vyas, Apoorv and Chen, Sanyuan and Feichtenhofer, Christoph and Dollár, Piotr and Hsu, Wei-Ning and Lee, Ann},
	month = dec,
	year = {2025},
	note = {arXiv:2512.18099 [eess]},
}

@inproceedings{liu_annotation-free_2024,
	address = {Waikoloa, HI, USA},
	title = {Annotation-free {Audio}-{Visual} {Segmentation}},
	copyright = {https://doi.org/10.15223/policy-029},
	isbn = {979-8-3503-1892-0},
	url = {https://ieeexplore.ieee.org/document/10484434/},
	doi = {10.1109/WACV57701.2024.00551},
	language = {en},
	urldate = {2026-02-12},
	booktitle = {2024 {IEEE}/{CVF} {Winter} {Conference} on {Applications} of {Computer} {Vision} ({WACV})},
	publisher = {IEEE},
	author = {Liu, Jinxiang and Wang, Yu and Ju, Chen and Ma, Chaofan and Zhang, Ya and Xie, Weidi},
	month = jan,
	year = {2024},
	pages = {5592--5602},
}

@inproceedings{nan_interventional_2021,
	address = {Nashville, TN, USA},
	title = {Interventional {Video} {Grounding} with {Dual} {Contrastive} {Learning}},
	copyright = {https://doi.org/10.15223/policy-029},
	isbn = {978-1-6654-4509-2},
	url = {https://ieeexplore.ieee.org/document/9578044/},
	doi = {10.1109/CVPR46437.2021.00279},
	language = {en},
	urldate = {2026-02-12},
	booktitle = {2021 {IEEE}/{CVF} {Conference} on {Computer} {Vision} and {Pattern} {Recognition} ({CVPR})},
	publisher = {IEEE},
	author = {Nan, Guoshun and Qiao, Rui and Xiao, Yao and Liu, Jun and Leng, Sicong and Zhang, Hao and Lu, Wei},
	month = jun,
	year = {2021},
	pages = {2764--2774},
}

@misc{akbar2025symmetryAsIntervention,
      title={An Analysis of Causal Effect Estimation using Outcome Invariant Data Augmentation}, 
      author={Uzair Akbar and Niki Kilbertus and Hao Shen and Krikamol Muandet and Bo Dai},
      year={2025},
      eprint={2510.25128},
      archivePrefix={arXiv},
      primaryClass={cs.LG},
      url={https://arxiv.org/abs/2510.25128},
}

@inproceedings{agrawal_dont_2018,
	address = {Salt Lake City, UT},
	title = {Don't {Just} {Assume}; {Look} and {Answer}: {Overcoming} {Priors} for {Visual} {Question} {Answering}},
	isbn = {978-1-5386-6420-9},
	shorttitle = {Don't {Just} {Assume}; {Look} and {Answer}},
	url = {https://ieeexplore.ieee.org/document/8578620/},
	doi = {10.1109/CVPR.2018.00522},
	language = {en},
	urldate = {2026-06-06},
	booktitle = {2018 {IEEE}/{CVF} {Conference} on {Computer} {Vision} and {Pattern} {Recognition}},
	publisher = {IEEE},
	author = {Agrawal, Aishwarya and Batra, Dhruv and Parikh, Devi and Kembhavi, Aniruddha},
	month = jun,
	year = {2018},
	pages = {4971--4980},
}

@misc{zhao_mar3_2026,
	title = {{MAR3}: {Multi}-{Agent} {Recognition}, {Reasoning}, and {Reflection} for {Reference} {Audio}-{Visual} {Segmentation}},
	shorttitle = {{MAR3}},
	url = {http://arxiv.org/abs/2603.27706},
	doi = {10.48550/arXiv.2603.27706},
	urldate = {2026-07-02},
	publisher = {arXiv},
	author = {Zhao, Yuan and Jia, Zhenqi and Zhang, Yongqiang},
	month = mar,
	year = {2026},
	note = {arXiv:2603.27706 [cs.MM]},
}

@misc{carion_sam_2026,
	title = {{SAM} 3: {Segment} {Anything} with {Concepts}},
	shorttitle = {{SAM} 3},
	url = {http://arxiv.org/abs/2511.16719},
	doi = {10.48550/arXiv.2511.16719},
	urldate = {2026-07-14},
	publisher = {arXiv},
	author = {Carion, Nicolas and Gustafson, Laura and Hu, Yuan-Ting and Debnath, Shoubhik and Hu, Ronghang and Suris, Didac and Ryali, Chaitanya and Alwala, Kalyan Vasudev and Khedr, Haitham and Huang, Andrew and Lei, Jie and Ma, Tengyu and Guo, Baishan and Kalla, Arpit and Marks, Markus and Greer, Joseph and Wang, Meng and Sun, Peize and Rädle, Roman and Afouras, Triantafyllos and Mavroudi, Effrosyni and Xu, Katherine and Wu, Tsung-Han and Zhou, Yu and Momeni, Liliane and Hazra, Rishi and Ding, Shuangrui and Vaze, Sagar and Porcher, Francois and Li, Feng and Li, Siyuan and Kamath, Aishwarya and Cheng, Ho Kei and Dollár, Piotr and Ravi, Nikhila and Saenko, Kate and Zhang, Pengchuan and Feichtenhofer, Christoph},
	month = mar,
	year = {2026},
	note = {arXiv:2511.16719 [cs.CV]},
}

@misc{you_music_2026,
	title = {Music {Audio}-{Visual} {Question} {Answering} {Requires} {Specialized} {Multimodal} {Designs}},
	url = {http://arxiv.org/abs/2505.20638},
	doi = {10.48550/arXiv.2505.20638},
	urldate = {2026-07-14},
	publisher = {arXiv},
	author = {You, Wenhao and Diao, Xingjian and Huang, Wenjun and Zhang, Chunhui and Kong, Keyi and Wu, Weiyi and Ma, Chiyu and Ouyang, Zhongyu and Wu, Tingxuan and Cheng, Ming and Vosoughi, Soroush and Gui, Jiang},
	month = apr,
	year = {2026},
	note = {arXiv:2505.20638 [cs.SD]},
}

@inproceedings{zha_implicit_2025,
	title = {Implicit {Counterfactual} {Learning} for {Audio}-{Visual} {Segmentation}},
	url = {https://openaccess.thecvf.com/content/ICCV2025/html/Zha_Implicit_Counterfactual_Learning_for_Audio-Visual_Segmentation_ICCV_2025_paper.html},
	language = {en},
	urldate = {2026-10-23},
	author = {Zha, Mingfeng and Li, Tianyu and Wang, Guoqing and Wang, Peng and Wu, Yangyang and Yang, Yang and Shen, Heng Tao},
	year = {2025},
	pages = {22349--22360},
}

@misc{sun_unveiling_2024,
	title = {Unveiling and {Mitigating} {Bias} in {Audio} {Visual} {Segmentation}},
	url = {http://arxiv.org/abs/2407.16638},
	doi = {10.48550/arXiv.2407.16638},
	urldate = {2026-10-23},
	publisher = {arXiv},
	author = {Sun, Peiwen and Zhang, Honggang and Hu, Di},
	month = jul,
	year = {2024},
	note = {arXiv:2407.16638 [cs.CV]},
}

@misc{ma_look_2025,
	title = {Look, {Listen}, and {Answer}: {Overcoming} {Biases} for {Audio}-{Visual} {Question} {Answering}},
	shorttitle = {Look, {Listen}, and {Answer}},
	url = {http://arxiv.org/abs/2404.12020},
	doi = {10.48550/arXiv.2404.12020},
	urldate = {2026-10-23},
	publisher = {arXiv},
	author = {Ma, Jie and Hu, Min and Wang, Pinghui and Sun, Wangchun and Song, Lingyun and Pei, Hongbin and Liu, Jun and Du, Youtian},
	month = mar,
	year = {2025},
	note = {arXiv:2404.12020 [cs.CV]},
}

@misc{chen_counterfactual_2023,
	title = {Counterfactual {Samples} {Synthesizing} and {Training} for {Robust} {Visual} {Question} {Answering}},
	url = {http://arxiv.org/abs/2110.01013},
	doi = {10.48550/arXiv.2110.01013},
	urldate = {2026-10-23},
	publisher = {arXiv},
	author = {Chen, Long and Zheng, Yuhang and Niu, Yulei and Zhang, Hanwang and Xiao, Jun},
	month = jun,
	year = {2023},
	note = {arXiv:2110.01013 [cs.CV]},
}

@misc{he_primed_2026,
	title = {{PRIMED}: {Adaptive} {Modality} {Suppression} for {Referring} {Audio}-{Visual} {Segmentation} via {Biased} {Competition}},
	shorttitle = {{PRIMED}},
	url = {http://arxiv.org/abs/2605.07154},
	doi = {10.48550/arXiv.2605.07154},
	urldate = {2026-10-23},
	publisher = {arXiv},
	author = {He, Yuchen and Zhang, Jing},
	month = may,
	year = {2026},
	note = {arXiv:2605.07154 [cs.CV]},
}

@misc{baid_dont_2026,
	title = {Don't {Let} the {Video} {Speak}: {Audio}-{Contrastive} {Preference} {Optimization} for {Audio}-{Visual} {Language} {Models}},
	shorttitle = {Don't {Let} the {Video} {Speak}},
	url = {http://arxiv.org/abs/2604.14129},
	doi = {10.48550/arXiv.2604.14129},
	urldate = {2026-10-23},
	publisher = {arXiv},
	author = {Baid, Ami and Xue, Zihui and Grauman, Kristen},
	month = aug,
	year = {2026},
	note = {arXiv:2604.14129 [cs.CV]},
}

@misc{selvakumar_audio-visual_2026,
	title = {Do {Audio}-{Visual} {Large} {Language} {Models} {Really} {See} and {Hear}?},
	url = {http://arxiv.org/abs/2604.02605},
	doi = {10.48550/arXiv.2604.02605},
	urldate = {2026-10-23},
	publisher = {arXiv},
	author = {Selvakumar, Ramaneswaran and Jayakumar, Kaousheik and Sakshi, S. and Ghosh, Sreyan and Gao, Ruohan and Manocha, Dinesh},
	month = apr,
	year = {2026},
	note = {arXiv:2604.02605 [cs.AI]},
}

@misc{chen_counterfactual_2020,
	title = {Counterfactual {Samples} {Synthesizing} for {Robust} {Visual} {Question} {Answering}},
	url = {http://arxiv.org/abs/2003.06576},
	doi = {10.48550/arXiv.2003.06576},
	urldate = {2026-10-28},
	publisher = {arXiv},
	author = {Chen, Long and Yan, Xin and Xiao, Jun and Zhang, Hanwang and Pu, Shiliang and Zhuang, Yueting},
	month = mar,
	year = {2020},
	note = {arXiv:2003.06576 [cs.CV]},
}
\bibliographystyle{tmlr}

\clearpage
\appendix
\section{Technical Details}
\label{sec:app_imp}
\subsection{CATI Implementation}
\label{app:cati}

\begin{figure}[h]
    \centering
    \includegraphics[width=0.9\linewidth]{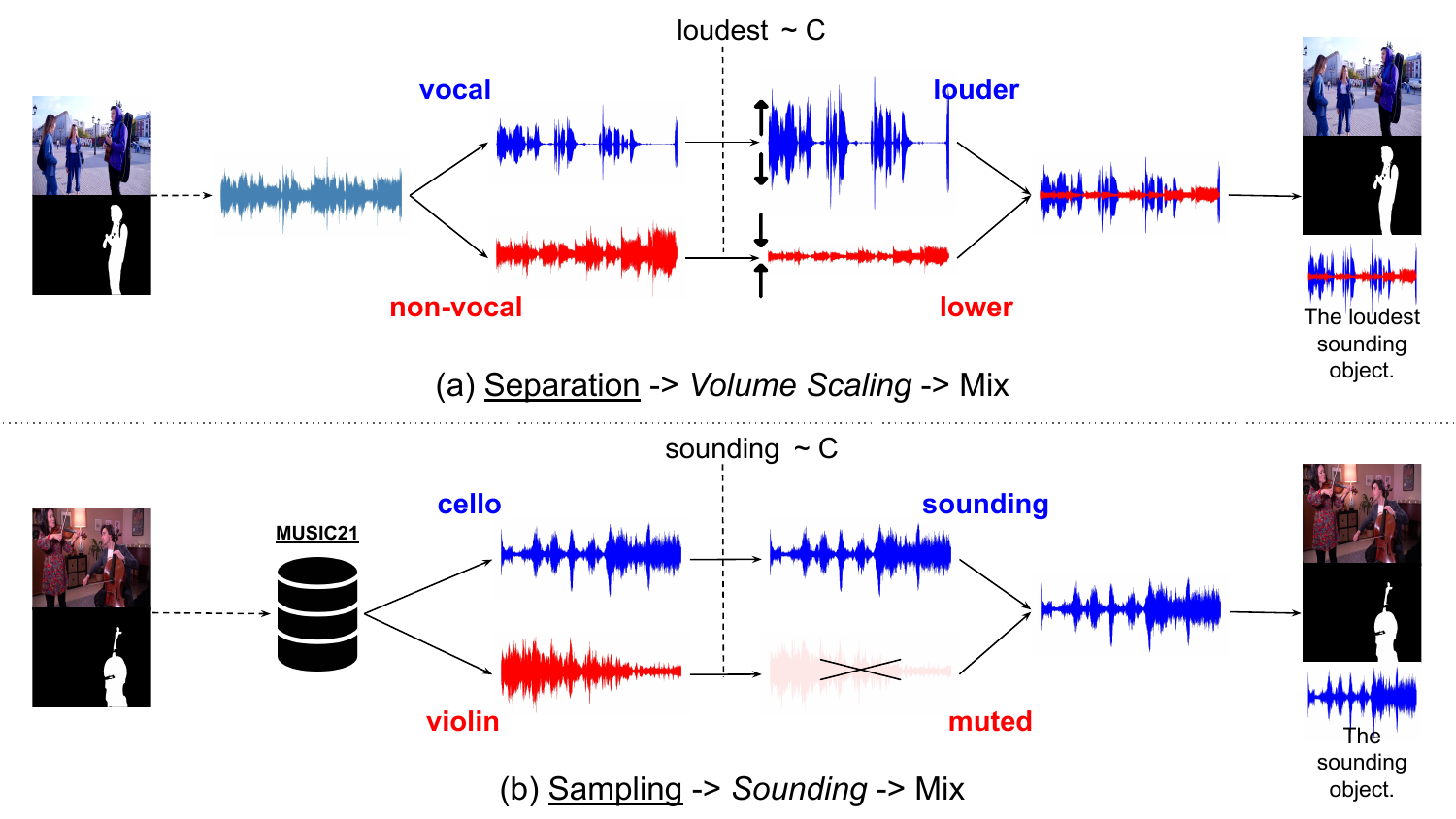}
    \caption{\textbf{Qualitative examples of the CATI workflow.} \textbf{(a) Separation-based intervention ($D_{sep}$):} Given a video of a man and a guitar where the mask targets the man, CATI separates the original audio into vocal and non-vocal stems. Based on the category, it assigns the {\color{blue}vocal as target} and {\color{red}non-vocal as reference}. Under the sampled keyword ``loudest'', it performs volume scaling by increasing the target amplitude while attenuating the reference. \textbf{(b) Sampling-based intervention ($D_{samp}$):} For a violin and cello scene where the mask targets the cello, CATI retrieves category-matched solo signals from MUSIC21~\citep{zhao_sound_2019}. It assigns the {\color{blue}cello as target} and {\color{red}violin as reference}; under the keyword ``sounding'', the target is preserved while the reference is masked. Both workflows conclude by mixing the augmented signals to generate new counterfactual samples with templated expressions.}
    \label{fig:cati_exp}
\end{figure}

The primary goal of \textbf{CATI} (Counterfactual Audio-Text Intervention) is to synthesize an interventional training distribution $\tilde{D}$ from the original dataset $D$, increasing conditional mutual information $I(M; S | V, E)$ as described in the main paper. By holding the visual context $d^{(v)}$ constant while manipulating the audio-text relationship, we force the model to reduce spurious visual-text shortcuts and rely on acoustic grounding. The full procedure is summarized in Algorithm~\ref{algo:cati} and visualized in Figure~\ref{fig:cati_exp}.

\begin{algorithm}[!t]
    \caption{CATI Pipeline. \label{algo:cati}}
    \SetAlgoLined
    \KwIn{Input dataset $D$, num. of samples $\tilde{N}$, expressions template $E$, keywords $C$}
    \KwOut{Augmented dataset $\tilde{D}$}
    sample $D_{sep}, D_{samp} \sim D$\;
    $\tilde{D} \gets \varnothing, j \gets 0$\;
    \While{$j < \tilde{N}$}{
        sample keyword $c \sim C$\;
        sample $d = \{d^{(v)}, d^{(m)}, d^{(s)}\} \sim D$\;
        assign $c^{(tgt)}, c^{(ref)}$ given $d^{(m)}$\;
        \If{$d \in D_{sep}$}{
            $s^{(tgt)}, s^{(ref)} \gets$ decompose via Separation (ht-demucs)\; 
        }\ElseIf{$d \in D_{samp}$}{
            $s^{(tgt)}, s^{(ref)} \gets$ decompose via Sampling (MUSIC21)\; 
        }\Else{
            skip current step\;
        }
        $\tilde{s}^{(tgt)}, \tilde{s}^{(ref)} \gets F_{aug}$ via Table~\ref{tab:aug}\;
        $\tilde{s} \gets \tilde{s}^{tgt} + \tilde{s}^{ref}$\;
        sample expression $e \sim E|c$\;
        $\tilde{d} \gets \{d^{(v)}, d^{(m)}, \tilde{s}, e\}$\;
        $\tilde{D} \gets \tilde{D} \cup \{\tilde{d}\}$\;
        $j \gets j+1$\;
    }    
\end{algorithm}

\paragraph{Audio Source Selection.}
Ref-AVSBench encompasses diverse acoustic events, including animals and machines~\citep{wang2024refavs}. However, CATI strategically utilizes musical audio as the primary source for augmentation. This decision is driven by the following key factors:
\begin{itemize}[leftmargin=*]
    \item \textbf{High-Resolution Separation Quality:} Leveraging specialized models like \texttt{ht-demucs}~\citep{rouard_hybrid_2022} for vocal/non-vocal separation provides significantly higher-quality stems than general sound separation frameworks~\citep{wang_soloaudio_2025,cheng_omnisep_2024,shi_sam_2025}.
    \item \textbf{Acoustic Density:} Solo musical data from MUSIC21~\citep{zhao_sound_2019} ensures clean, dense audio signals that allow for precise manipulation of state-based attributes like rhythm and volume. Unlike sparse signals such as intermittent animal calls, which contain long silent intervals~\citep{you_music_2026}, dense musical scenes are essential for diagnosing fine-grained audio grounding and performing effective temporal manipulations. 
\end{itemize}

\paragraph{Source Decomposition.}
For each sample $d = \{d^{(v)}, d^{(m)}, d^{(s)}\} \in D$, we identify a target category $c^{(tgt)}$ and a reference category $c^{(ref)}$ from the video-level category annotation. We then decompose the audio into target and reference signals ($s^{(tgt)}, s^{(ref)}$) using two distinct subsets (i.e., $D_{sep}$ and $D_{samp}$) to optimize quality:
\begin{enumerate}[label=(\roman*)]
    \item \textbf{Separation for $D_{sep}$:} For vocal and non-vocal scenes, we split the original mixture audio into stems using \texttt{ht-demucs}~\citep{rouard_hybrid_2022} to obtain $s^{(voc)}$ and $s^{(nov)}$.
    \item \textbf{Sampling for $D_{samp}$:} For multi-instrument scenes where original separation is non-trivial, we retrieve category-matched solo signals from MUSIC21~\citep{zhao_sound_2019} to simulate clean multi-source environments.
\end{enumerate}

\paragraph{State Manipulation.}
We apply the keyword-conditioned transformation function $F_{aug}$ to $s^{(tgt)}$ and $s^{(ref)}$ using the asymmetric parameters detailed in Table~\ref{tab:aug}. These transformations, including \textbf{Volume Scaling}, \textbf{Rhythm Stretching}, and \textbf{Temporal Masking}, are designed to make the target signal satisfy the sampled keyword $c$ (e.g., making the target signal ``loudest'' by up-scaling its amplitude while down-scaling the reference).

\paragraph{Counterfactual Composition.}
In the final stage, the manipulated signals are mixed to form the interventional audio $\tilde{s} = \tilde{s}^{(tgt)} + \tilde{s}^{(ref)}$. This audio is paired with a natural language expression $e$ sampled from the templates in Table~\ref{tab:exp_tmp}. Because the visual frames and the target mask remain fixed while the audio-text mapping changes, the model must ground its segmentation decision in the acoustic evidence to minimize training loss.

\begin{table}[!t]
    \caption{\textbf{Function of Augmentation $F_{aug}$.} We organize keywords into multiple types, using the same augmentation method. Target Signal $s^{(tgt)}$, Reference Signal $s^{(ref)}$, and $c$ are the inputs. Given $c$, each input uses its parameters with the corresponding method. We specify the parameters to produce 10-second audio signal as follows: $\alpha_{min}^{+} = 1.25; \alpha_{max}^{+} = 1.5; \alpha_{min}^{-} = 0.3; \alpha_{max}^{-} = 0.5; \gamma_{min}^{+} = 1.25; \gamma_{max}^{+} = 1.5; \gamma_{min}^{-} = 0.3; \gamma_{max}^{-} = 0.5; \Delta t \sim U(1, 5) \cdot sampling\ rate$.}
    \label{tab:aug}
    \centering
    \renewcommand{\arraystretch}{1.1}
    \resizebox{\textwidth}{!}
    {
        \begin{tabular}{l|l|l|l|l}
           \hline
           Type & Keywords ($c$) & Method & Target Signal ($s^{(tgt)}$) & Reference Signal ($s^{(ref)}$) \\
           \hline
           Volume & Loudest & $\tilde{s}(t) = \alpha \cdot s(t).$ & $\alpha \sim U(\alpha_{min}^{+}, \alpha_{max}^{+})$ & $\alpha \sim U(\alpha_{min}^{-}, \alpha_{max}^{-})$ \\
           Volume & Lowest & $\tilde{s}(t) = \alpha \cdot s(t).$ & $\alpha \sim U(\alpha_{min}^{-}, \alpha_{max}^{-})$ & $\alpha \sim U(\alpha_{min}^{+}, 
           \alpha_{max}^{+})$ \\
           \hline
           Rhythm & Fastest & $\tilde{s} = \mathrm{TS}_\gamma(s).$ & $\gamma \sim U(\gamma_{min}^{+}, \gamma_{max}^{+})$ & $\gamma \sim U(\gamma_{min}^{-}, \gamma_{max}^{-})$ \\
           Rhythm & Slowest & $\tilde{s} = \mathrm{TS}_\gamma(s).$ & $\gamma \sim U(\gamma_{min}^{-}, \gamma_{max}^{-})$ & $\gamma \sim U(\gamma_{min}^{+}, \gamma_{max}^{+})$ \\
           \hline
           Temporal & First & $\tilde{s}(t) = \mathbf{1}[t \notin \mathcal{T}] \cdot s(t).$ & $\mathcal{T} = \varnothing$ & $\mathcal{T} = [0, \Delta t]$ \\
           Temporal & Last & $\tilde{s}(t) = \mathbf{1}[t \notin \mathcal{T}] \cdot s(t).$ & $\mathcal{T} = \varnothing$ & $\mathcal{T} = [T - \Delta t, T]$ \\
           Temporal & Longest & $\tilde{s}(t) = \mathbf{1}[t \notin \mathcal{T}] \cdot s(t).$ & $\mathcal{T} = \varnothing$ & $\mathcal{T} = [t_0, t_0+\Delta t]$ \\
           Temporal & Shortest & $\tilde{s}(t) = \mathbf{1}[t \notin \mathcal{T}] \cdot s(t).$ & $\mathcal{T} = [t_0, t_0+\Delta t]$ & $\mathcal{T} = \varnothing$ \\
           \hline
           Sounding & Sounding & $\tilde{s}(t) = \mathbf{1}[t \notin \mathcal{T}] \cdot s(t).$ & $\mathcal{T} = \varnothing$ & $\mathcal{T} = [0,T]$ \\
           Muted & Muted & $\tilde{s}(t) = \mathbf{1}[t \notin \mathcal{T}] \cdot s(t).$ & $\mathcal{T} = [0,T]$ & $\mathcal{T} = \varnothing$ \\
           \hline
        \end{tabular}
    }
\end{table}

\begin{table}[t]
    \caption{\textbf{Expressions Template $E$.} We listed 2 examples per keyword.}
    \label{tab:exp_tmp}
    \centering
        \begin{tabular}{c|p{11cm}}
        \toprule
        Keyword & Expressions \\
        \midrule
        \multirow{2}{*}{Loudest} & The object making the loudest sound. \\ 
        & The object with the highest volume. \\
        \midrule
        \multirow{2}{*}{Lowest} & The object making the lowest sound. \\ 
        & The object with the lowest volume. \\
        \midrule
        \multirow{2}{*}{Fastest} & The object making the fastest rhythm. \\
        & The object with the fastest tempo. \\
        \midrule
        \multirow{2}{*}{Slowest} & The object making the slowest rhythm. \\
        & The object with the slowest tempo. \\
        \midrule
        \multirow{2}{*}{First} & The first object making the sound. \\
        & The first object emitting the sound. \\
        \midrule
        \multirow{2}{*}{Last} & The last object making the sound. \\
        & The last object emitting the sound. \\
        \midrule
        \multirow{2}{*}{Longest} & The object with the longest sound duration. \\
        & The object making the longest sound duration. \\
        \midrule
        \multirow{2}{*}{Shortest} & The object with the shortest sound duration. \\
        & The object making the shortest sound duration. \\
        \midrule
        \multirow{2}{*}{Sounding} & The object making the sound. \\
        & The sounding object. \\
        \midrule
        \multirow{2}{*}{Muted} & The instrument is muted. \\
        & The instrument didn't make any sound. \\
        \bottomrule
        \end{tabular}
\end{table}

\paragraph{Duration Handling.} Volume scaling and temporal masking preserve the length of a signal, whereas $\mathrm{TS}_\gamma$ does not. For the rhythm keywords we therefore crop a $60$~s excerpt
before stretching and retain the first $10$~s of the result; since $\gamma \leq 1.5$, the stretched excerpt is at least $40$~s long, so a full $10$~s window is always available. Where the manipulated target and reference differ in length, the shorter signal is zero-padded to
match before mixing, and the mixture is peak-normalised if it exceeds unit amplitude.

\paragraph{Verification.} We verify each composed mixture against its assigned keyword. The attribute is measured on the manipulated stems with an estimator independent of the manipulation: integrated loudness (LUFS) for volume, the inverse of the median inter-onset interval for rhythm, and energy-based voice activity detection for duration and onset position, and we test only whether the target reference ordering matches the keyword. A sample whose keyword asserts presence rather than a relation, or whose stems the estimator cannot order, is reported as untested rather than as satisfying the relation; every sample is retained whatever its verdict. Across the generated set of $16{,}559$ mixtures, $5.5\%$ do not satisfy their assigned relation and a further $9.9\%$ are untested because the measured ordering falls within
estimator noise, almost all of them rhythm pairs whose onset-rate intervals are too wide
to order. Table~\ref{tab:abs_noise} reports the effect of this label noise on training.

\subsection{Training Details}
\label{ref:training}

\paragraph{CATI Statistics.}
CATI draws on $1{,}874$ of the $14{,}113$ Ref-AVS training samples: $710$ through the Separation path ($D_{sep}$) and $1{,}164$ through the Sampling path ($D_{samp}$). Each source sample yields one counterfactual sample per applicable keyword, giving $|\tilde{D}| = 16{,}559$, so instruction tuning runs on $|D \cup \tilde{D}| = 30{,}672$ samples.

We first perform audio-text alignment for two epochs using a learning rate of $1\times10^{-4}$ and a batch size of 4 per GPU. Next, we finetune on Ref-AVS and train with \textbf{CATI} generated samples for three epochs using a learning rate of $4\times10^{-5}$ and a batch size of $1$ per GPU (effective batch size $8$ across $8$ GPUs). We set the LoRA~\citep{hu_lora_2021} rank to 128 with a scaling factor of 256. We use the AdamW optimizer and bfloat16 precision for training. All experiments are conducted on 8 NVIDIA RTX A5000 GPUs.

\subsection{Counterfactual Paired Test Set}
\label{app:cfset}
The paired test set of Section~\ref{sec:cp} is composed by the same State Manipulation
and Counterfactual Composition stages as the training augmentation, over material those
stages never see in training and stems from a different separation front-end. It also
includes two manual validation stages that have no counterpart in training. We describe each stage below and report how much material it removed.

\paragraph{Candidate videos.}
A video is eligible when two of its annotated objects sound simultaneously in a musical
scene, since a counterfactual pair can only be formed where the target of an expression
such as ``the loudest sounding object'' can be changed by re-ordering sources that are both
audible. The Seen test split contributes $199$ musical scenes, holding $348$ annotated sources between them.

\paragraph{Separation.}
Each annotated source is separated from the original soundtrack with
OmniSep~\citep{cheng_omnisep_2024}, prompted by the object's subcategory name, one stem per
source. The training augmentation instead uses ht-demucs~\citep{rouard_hybrid_2022} stems and MUSIC21~\citep{zhao_sound_2019} solo recordings, so no part of the separation front-end is shared between the two sets.

\paragraph{Validation of the separated signal.}
An annotator listens to each separated stem and discards those in which the intended source
is not cleanly isolated, since a manipulation applied to a contaminated stem does not change
the attribute it is supposed to change. Of the $199$ videos, $10$ survive with two usable
sources each, giving the $20$ annotated targets the set is composed from.

\paragraph{Manipulation and pairing.}
For each retained video and each keyword, the State Manipulation and Counterfactual
Composition stages of Appendix~\ref{app:cati} are applied once per annotated target,
using the same $F_{aug}$ of Table~\ref{tab:aug} and the same templates of
Table~\ref{tab:exp_tmp} as the training augmentation. The two resulting samples share a video, a keyword and their visual frames, and differ only in which object the manipulated audio makes the referent; together they are a counterfactual pair. The expression of each member is drawn independently from the templates of that keyword, so the two members of a pair always ask for the same acoustic attribute but not always in the same words.

\paragraph{Verification and validation of the composed result.}
Every composed mixture is checked by the post-hoc verifier of Appendix~\ref{app:cati}, and a second annotator pass then reviews the composed audio against its assigned keyword. The two stages are nested: every sample the verifier flagged was also removed by the annotator, who removed further samples the estimator had passed. A pair is retained only if both of its members survive, so a single unusable member removes the pair.

Table~\ref{tab:cfstages} reports the size of the set at each selection stage. Every retained pair has exactly two members, giving $83$ pairs over $166$ samples and $10$ videos. Six of those
videos have a source YouTube ID that appears in no training clip, and form the Non-overlap
column of Table~\ref{tab:counterfactual_testing} with $49$ pairs over $98$ samples.

\begin{table}[h]
\centering
\caption{\textbf{Construction of the counterfactual paired test set.} A pair is one
$(\text{video}, \text{keyword})$ group whose members differ in their target.}
\label{tab:cfstages}
\begin{tabular}{lrrr}
\toprule
Stage & Videos & Pairs & Samples \\
\midrule
Separated with OmniSep & $199$ & -- & -- \\
After validation of the separated result & $10$ & -- & -- \\
Composed & $10$ & $100$ & $200$ \\
After validation of the composed result & $10$ & $83$ & $166$ \\
\bottomrule
\end{tabular}
\end{table}

The set and its paraphrased variant are released with their audio, together with the selection of sources separated, the selection of targets composed, the separation script and the code that composes the counterfactual pairs. Because the manipulation parameters are sampled and the two validation stages are human judgements, each run of the pipeline yields a different set of the same construction, and the set evaluated here is therefore part of the release. The subsets evaluated in Table~\ref{tab:counterfactual_testing} are released as separate metadata files.

\section{Details of C-Ref-AVSBench}
\label{sec:app_benchmark}
 Table~\ref{tab:testing_set} presents the comparative statistics between the original Ref-AVSBench~\citep{wang2024refavs} and our refined \textbf{C-Ref-AVSBench}. The refinement process is designed to enable a more granular modality-specific diagnosis while ensuring fair evaluation conditions.

\begin{table}[!t]
    \caption{\textbf{Statistics of C-Ref-AVSBench.} We filter near-duplicate videos to ensure fair evaluation across modality-specific subsets.}
    \label{tab:testing_set}
    \centering
    \renewcommand{\arraystretch}{1.2}
    \resizebox{\textwidth}{!}
    {
        \begin{tabular}{l||rr|rrr|rrr}
        \hline
        Dataset & Uniq. Video & \textbf{Overall} & \textbf{Audio-Centric} & AV-Grounded & Visual-Centric & Volume & Temporal & Rhythm \\
        \hline
        Ref-AVSBench Seen & 273 & 2288 & 630 & 1115 & 543 & 90 & 113 & 64 \\
        C-Ref-AVSBench & 115 & 918 & 308 & 432 & 178 & 31 & 62 & 20 \\
        \hline
        \end{tabular}
    }
\end{table}

\begin{figure}[!t]
    \centering
    \includegraphics[width=.8\linewidth]{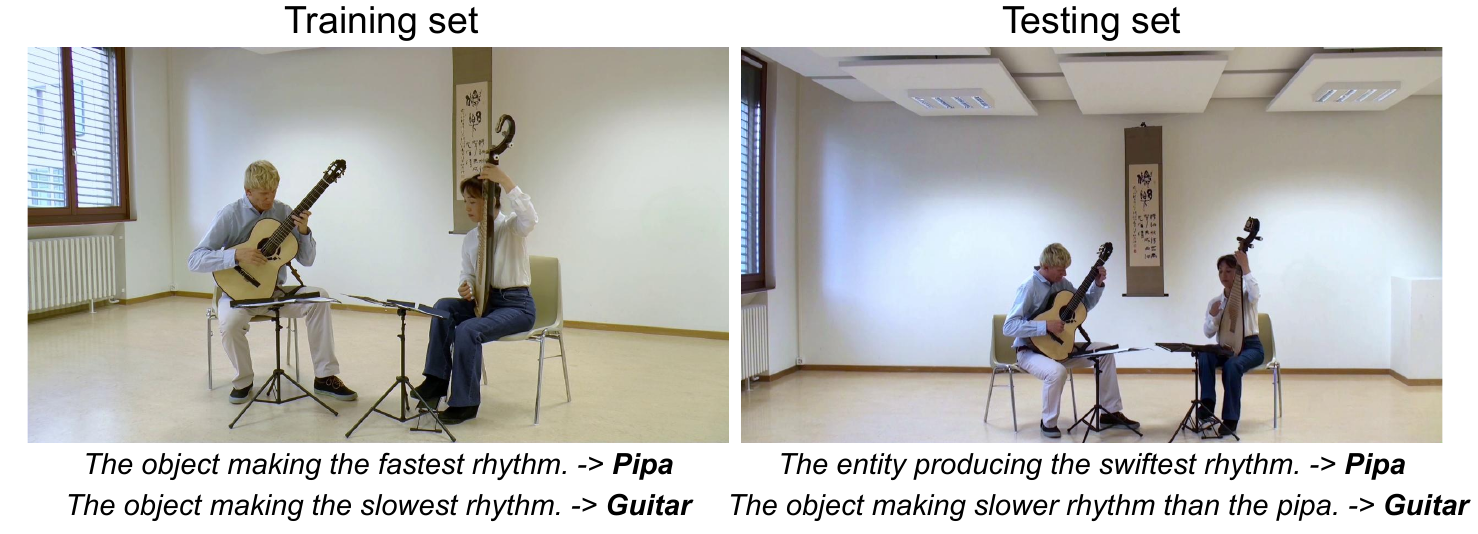}
    \caption{\textbf{Example of video leakage between sets.} The source video \texttt{Pe1LuVFTczE} appears in both the training and testing sets as differently timestamped clips, with similar visual content, semantically equivalent expressions and the same ground-truth mask categories, potentially inflating performance scores.}
    \label{fig:bias_video}
\end{figure}

\paragraph{Mitigating Data Leakage.} 
A critical observation in the original Ref-AVSBench is that approximately $60\%$ of the testing clips share their source YouTube ID with a training clip. While these clips utilize different timestamps, they frequently share near-identical visual scenes, semantically equivalent expressions and the same ground-truth mask categories. As illustrated in Figure~\ref{fig:bias_video}, such overlap allows models to rely on visual memorization rather than true multimodal reasoning, leading to overoptimistic performance metrics. By filtering these shared source YouTube IDs, C-Ref-AVSBench provides a fair benchmark to evaluate whether performance gains stem from genuine audio grounding or simple shortcut learning.

\paragraph{Expression Categorization and Modality Reliance.} 
To diagnose how models leverage different cues, we categorize expressions into three distinct subsets based on their linguistic and acoustic requirements (examples in Table~\ref{tab:exp_typ}):
\begin{itemize}[leftmargin=*]
    \item \textbf{Visual-Centric:} Expressions that lack acoustic keywords (e.g., ``sound'', ``sing'') and can be resolved using vision and text alone.
    \item \textbf{AV-Grounded:} Expressions containing acoustic keywords alongside explicit semantic (e.g., ``piano'', ``boy'') or spatial (e.g., ``left of'') cues. These allow models to potentially exploit visual-text shortcuts.
    \item \textbf{Audio-Centric:} Expressions consisting solely of acoustic keywords without explicit visual or spatial cues, targeting acoustic disambiguation.
\end{itemize}

\begin{table}[!t]
    \caption{\textbf{Examples of each expressions type.} We categorize expressions to diagnose modality reliance and mitigate lexical shortcuts. Listed 5 examples per type.}
    \label{tab:exp_typ}
    \centering
        \begin{tabular}{c|p{10cm}}
        \toprule
        Type & Expressions \\
        \midrule
        \multirow{5}{*}{Audio-Centric} & The object making the loudest sound. \\ 
        & The object making a sound with a faster rhythm. \\
        & The object making the shortest sound duration. \\
        & The object that keeps making sound at all times. \\
        & The source of the sound. \\
        \midrule
        \multirow{5}{*}{AV-Grounded} & The boy playing ukulele and singing. \\ 
        & The object making a sound by being played by the woman. \\
        & The object making a sound by being played by the man keeping standing. \\
        & The object making louder sound than the piano. \\
        & The violin on the left of the sounding piano. \\
        \midrule
        \multirow{5}{*}{Visual-Centric} & The object being held by the woman. \\
        & The object being played by the individual on the right. \\
        & The yellow guitar. \\
        & The boy behind the guitar \\
        & The object play an instrument standing in the middle. \\
        \bottomrule
        \end{tabular}
\end{table}

\paragraph{Human Validation.}
To validate the keyword-based assignment, we sampled $100$ expressions at random and annotated them independently against the audio-visual content of the corresponding video, blind to the rule output. The rule and human labels agree on $96\%$ of expressions. The annotated set and the annotation guideline are released.

\section{Additional Experiments and Analysis}
\label{sec:app_extra}
Section~\ref{ref:ablations} ablated the core design choices of \textbf{MISA} and \textbf{CATI} on the final system. This appendix reports further analyses: robustness to label noise in the CATI mixtures (Appendix~\ref{ref:noise}), a step-matched control that rules out additional optimization as the source of the gain (Appendix~\ref{ref:step}), the choice of source-decomposition method used inside CATI (Appendix~\ref{ref:sd}), the interaction between audio encoder, segmentation backbone, and MLLM backbone under CATI training (Appendix~\ref{ref:arch}), and a category-wise breakdown of where the gains arise (Appendix~\ref{ref:category}). Appendix~\ref{ref:limitation} discusses limitations and the scope of the intervention.

\subsection{Data noise ablations}
\label{ref:noise}

CATI assigns each mixture an attribute relation, and the post-hoc verification described in Appendix~\ref{sec:app_imp} finds that $5.5\%$ of mixtures do not satisfy the relation assigned to them. Table~\ref{tab:abs_noise} varies this proportion by randomly reassigning expressions to a further fraction of samples; the $0\%$ row instead removes the mixtures the verifier flags, and the remaining rows add randomised expressions on top of our setting; the $100\%$ row corresponds to the random-expression condition of Table~\ref{tab:abs_data_method}. The drop column reports the difference from our $5.5\%$ setting, computed per sample on the same videos, so a positive value indicates worse performance.
 
Differences up to $10\%$ noise include zero and are not distinguishable from our setting ($0.2 \pm 1.8$ at $0\%$ and $1.6 \pm 2.0$ at $10\%$ on Audio-Centric). Degradation becomes significant from $30\%$ onward, so the pipeline is insensitive to label noise at the level our verification measures.

\begin{table}[!tb]
    \caption{\textbf{Ablation study of Data noise from CATI.} Drop is the difference from the $5.5\%$ setting, computed per sample on the same videos, so a positive value means worse performance.}
    \label{tab:abs_noise}
    \centering
    \resizebox{0.8\textwidth}{!}
    {
        \begin{tabular}{l|cc|cc}
        \hline
        \multirow{2}{*}{Noise percentage} & \multicolumn{2}{c|}{Audio-Centric} & \multicolumn{2}{c}{Overall}\\
         & $\mathcal{J}$\&$\mathcal{F}$ & Drop ($\uparrow$) & $\mathcal{J}$\&$\mathcal{F}$ & Drop ($\uparrow$) \\
        \hline
        0\% & 86.2 $\pm$ 4.2 & 0.2 $\pm$ 1.8 & 84.6 $\pm$ 2.7 & 0.2 $\pm$ 1.2 \\
        5.5\% (Ours) & 86.4 $\pm$ 3.7 & - & 84.8 $\pm$ 2.4 & - \\
        10\% & 84.8 $\pm$ 4.2 & 1.6 $\pm$ 2.0 & 84.2 $\pm$ 2.7 & 0.6 $\pm$ 1.4 \\
        30\% & 83.0 $\pm$ 4.9 & \textbf{3.4 $\pm$ 3.1} & 83.4 $\pm$ 2.6 & 1.4 $\pm$ 1.4 \\
        50\% & 82.4 $\pm$ 4.6 & \textbf{4.0 $\pm$ 2.8} & 83.1 $\pm$ 2.8 & 1.8 $\pm$ 1.7 \\
        100\% & 77.2 $\pm$ 5.2 & \textbf{9.2 $\pm$ 3.3} & 81.5 $\pm$ 2.9 & \textbf{3.4 $\pm$ 1.7} \\
        \hline
        \end{tabular}
    }
\end{table}

\subsection{Step-matched ablations}
\label{ref:step}

\begin{wraptable}{!r}{0.4\textwidth}
    \caption{\textbf{Ablation study of Step-matched training for MISA.}}
    \label{tab:abs_step}
    \centering
    \renewcommand{\arraystretch}{1.0}
    \resizebox{0.4\textwidth}{!}
    {
        \begin{tabular}{l|cc}
        \hline
        Methods & Audio-Centric & Overall \\
        \hline
        MISA & 81.7 $\pm$ 4.7 & 83.2 $\pm$ 2.7 \\
        MISA (step-matched) & 80.8 $\pm$ 4.7 & 83.2 $\pm$ 2.8 \\
        MISA $+$ CATI & 86.4 $\pm$ 3.7 & 84.8 $\pm$ 2.4 \\
        \hline
        \end{tabular}
    }
\end{wraptable}

CATI increases both the number of training samples and the number of gradient steps, Table~\ref{tab:abs_step} matches the step budget directly: MISA (step-matched) is trained for the same number of gradient steps as MISA + CATI using duplicated original data, leaving the presence of counterfactual pairs as the only remaining difference. Matching the budget does not reproduce the gain ($80.8$ against $86.4$ on Audio-Centric), so the improvement is not a consequence of additional optimization.

\subsection{Ablation of Source Decomposition Methods}
\label{ref:sd}

\begin{wraptable}{!r}{0.65\textwidth}
    \caption{\textbf{Ablation study of Source Decomposition methods within CATI.}}
    \label{tab:abs_decompose}
    \centering
    \renewcommand{\arraystretch}{1.0}
    \resizebox{0.65\textwidth}{!}
    {
        \begin{tabular}{ll||cc}
        \hline
        Methods & Sources & \textbf{Audio-Centric} & \textbf{Overall} \\
        \hline
        - & - & 81.7 $\pm$ 4.7 & 83.2 $\pm$ 2.7 \\
        \hline
        \textit{Separation methods} & & & \\
        SoloAudio~\citep{wang_soloaudio_2025} & Music & 83.1 $\pm$ 4.4 & 82.8 $\pm$ 2.7 \\
        OmniSep~\citep{cheng_omnisep_2024} & Music & 81.1 $\pm$ 4.7 & 82.1 $\pm$ 2.9 \\
        SAM-Audio~\citep{shi_sam_2025} & Music & 77.7 $\pm$ 4.9 & 81.0 $\pm$ 2.9 \\
        SAM-Audio~\citep{shi_sam_2025} & All & 77.6 $\pm$ 5.5 & 81.3 $\pm$ 3.0 \\
        ht-demucs~\citep{rouard_hybrid_2022} & Vocal & 85.0 $\pm$ 4.2 & 84.1 $\pm$ 2.8 \\
        \hline
        \hline
        \textit{\textbf{Ours}} & & & \\
        \makecell{ht-demucs $+$\\MUSIC21~\citep{zhao_sound_2019}} & Music & \textbf{86.4 $\pm$ 3.7} & \textbf{84.8 $\pm$ 2.4} \\
        \hline
        \end{tabular}
    }
    
\end{wraptable}

The quality of the counterfactual mixture is heavily dependent on the precision of the underlying separation framework and data source. We evaluate performance across different intervened sources: ``All'' refers to the inclusion of all acoustic scenes (e.g., animals, machines, and music) , while ``Music'' encompasses both instrumental and ``Vocal'' scenes. As shown in Table~\ref{tab:abs_decompose}, various separation baselines, including SoloAudio~\citep{wang_soloaudio_2025}, OmniSep~\citep{cheng_omnisep_2024}, or SAM-Audio~\citep{shi_sam_2025} often act as a bottleneck because they struggle with the high-density acoustic overlap common in Ref-AVS scenes. In contrast, utilizing ht-demucs~\citep{rouard_hybrid_2022} alone yields an Audio-Centric score of 85.0. This suggests that ht-demucs provides high-fidelity stems that are robust enough to break visual-text shortcuts even without the addition of external sampled data from MUSIC21~\citep{zhao_sound_2019}.

\begin{table}[!h]
    \caption{\textbf{Comparisons of model architectures.} \textbf{CATI} indicates whether Counterfactual Audio-Text Intervention is used during training. {\setlength{\fboxsep}{1pt}\colorbox{lightblue}{Blue row}} is our best model.}
    \label{tab:abs_extra}
    \centering
    \renewcommand{\arraystretch}{1.1}
    \setlength{\tabcolsep}{2.0pt}
    \resizebox{0.95\textwidth}{!}
    {
        \begin{tabular}{lllc||ccc|ccc|ccc}
        \hline
        \multirow{3}{*}{Audio Enc.} & \multirow{3}{*}{Seg. Arch.} & \multirow{3}{*}{MLLM Arch.} & \multirow{3}{*}{CATI} & \multicolumn{3}{c|}{Ref-AVSBench} & \multicolumn{6}{c}{C-Ref-AVSBench} \\
        & & & & \multicolumn{3}{c|}{Seen} & \multicolumn{3}{c|}{Overall} & \multicolumn{3}{c}{Audio-Centric} \\
        & & & & $\mathcal{J}$ & $\mathcal{F}$ & $\mathcal{J}$\&$\mathcal{F}$ & $\mathcal{J}$ & $\mathcal{F}$ & $\mathcal{J}$\&$\mathcal{F}$ & $\mathcal{J}$ & $\mathcal{F}$ & $\mathcal{J}$\&$\mathcal{F}$ \\
        \hline
        BEATs & SAM & InternVL2.5-1B &  & 47.9 & 64.0 & 55.9 & 53.0 & 68.0 & 60.5 & 57.9 & 73.6 & 65.8 \\
        BEATs & SAM & InternVL2.5-1B & $\checkmark$ & 63.8 & 77.6 & 70.7 & 65.7 & 79.4 & 72.6 & 68.1 & 82.9 & 75.5 \\
        \hline
        \textbf{MERT} & SAM & InternVL2.5-1B &  & 66.4 & 78.9 & 72.6 & 67.5 & 80.3 & 73.9 & 67.2 & 80.4 & 73.8 \\
        \textbf{MERT} & SAM & InternVL2.5-1B & $\checkmark$ & 69.8 & 81.5 & 75.7 & 70.1 & 82.9 & 76.5 & 70.1 & 83.7 & 76.9 \\
        \hline
        \hline
        BEATs & SAM 2 & Sa2VA-1B &  & 75.6 & 86.0 & 80.8 & 76.7 & 87.6 & 82.2 & 73.2 & 85.8 & 79.5 \\
        BEATs & SAM 2 & Sa2VA-1B & $\checkmark$ & 75.5 & 85.8 & 80.7 & 78.0 & 88.1 & 83.1 & 77.9 & 88.6 & 83.2 \\
        \hline
        \textbf{MERT} & SAM 2 & Sa2VA-1B &  & 76.4 & 86.5 & 81.4 & 78.1 & 88.3 & 83.2 & 76.2 & 87.2 & 81.7 \\
        \rowcolor{lightblue}
        \textbf{MERT} & SAM 2 & Sa2VA-1B & $\checkmark$ & \textbf{77.0} & \textbf{87.0} & \textbf{82.0} & \textbf{79.9} & \textbf{89.7} & \textbf{84.8} & \textbf{81.6} & \textbf{91.2} & \textbf{86.4} \\
        \hline
        \end{tabular}
    }
    
\end{table}

\subsection{Architecture Comparison}
\label{ref:arch}
This complements the audio-encoder ablation in Table~\ref{tab:abs_arch} by additionally varying the segmentation and MLLM backbones, and by isolating the effect of CATI within each configuration. Our architectural ablation (see Table~\ref{tab:abs_extra}) reveals that robust Ref-AVS performance requires both a dedicated audio encoder and interventional training. Because this sweep varies the segmentation and MLLM backbones together, it establishes that the effect of CATI is consistent across configurations rather than isolating the contribution of either component. Transitioning from BEATs~\citep{chen_beats_2023} to MERT~\citep{li_mert_2023} improves Audio-Centric performance in every configuration. However, architecture alone cannot solve modality bias; the consistent gains observed after integrating CATI across both InternVL~\citep{chen_internvl_2024} and Sa2VA~\citep{yuan_sa2va_2025} backbones prove that counterfactual supervision is a necessary regularizer. It forces the MLLM to utilize the acoustic features instead of defaulting to visual-text shortcuts.

\begin{table}[!t]
    \caption{\textbf{Category-wise results.}}
    \label{tab:abs_category}
    \centering
    \renewcommand{\arraystretch}{1.0}
    \resizebox{\textwidth}{!}
    {
        \begin{tabular}{l|cccc||cccc}
        \hline
        \multirow{2}{*}{Category} & \multicolumn{4}{c||}{Overall} & \multicolumn{4}{c}{Audio-Centric} \\
        & Num. of samples & w/. BEATs & MISA & MISA $+$ CATI & Num. of samples & w/. BEATs & MISA & MISA $+$ CATI \\
        \hline
        Musical & 519 & 78.9 $\pm$ 3.6 & 80.9 $\pm$ 3.7 & \textbf{82.4 $\pm$ 3.3} & 139 & 71.2 $\pm$ 7.4 & 76.0 $\pm$ 7.3 & \textbf{82.3 $\pm$ 5.5} \\
        Human & 158 & 90.0 $\pm$ 3.7 & 89.4 $\pm$ 3.6 & \textbf{92.1 $\pm$ 3.2} & 44 & 87.4 $\pm$ 8.9 & 82.4 $\pm$ 9.7 & \textbf{95.1 $\pm$ 2.1} \\
        Animal & 24 & 90.0 $\pm$ 11.5 & 93.7 $\pm$ 9.9 & \textbf{96.4 $\pm$ 3.8} & 10 & 87.2 $\pm$ 28.5 & \textbf{97.6 $\pm$ 1.6} & 94.7 $\pm$ 9.8 \\
        Machine & 152 & 85.5 $\pm$ 7.1 & 86.8 $\pm$ 6.6 & \textbf{87.1 $\pm$ 6.1} & 115 & 85.8 $\pm$ 8.2 & 86.8 $\pm$ 8.0 & \textbf{87.4 $\pm$ 7.2} \\
        Static objects & 65 & 78.2 $\pm$ 9.4 & 73.4 $\pm$ 10.7 & \textbf{77.3 $\pm$ 8.3} & 0 & - & - & - \\
        \hline
        \end{tabular}
    }
    
\end{table}

\subsection{Category-wise Evaluation}
\label{ref:category}
Our augmentation is built from musical and vocal sources, and Table~\ref{tab:abs_category} reports where its benefit falls. On Audio-Centric expressions the gain concentrates in Musical and Human, the two domains CATI synthesizes, while Machine is essentially unchanged and Animal decreases on a subset of only $10$ samples. Weighted by sample count, almost all of the Audio-Centric improvement therefore originates in the intervened domains.
 
The table also compares audio encoders, with CATI held out of both columns. On Audio-Centric expressions the advantage of MERT over BEATs is confined to Musical, while BEATs is stronger on Human, Machine is unchanged and Animal rests on 10 samples, so the advantage is not uniform across acoustic events and tracks the pretraining domain.

\begin{wraptable}{!r}{0.4\textwidth}
\centering
\caption{\textbf{Evaluation on R2-AVSBench}.}
\label{tab:r2avs}
    \resizebox{0.4\textwidth}{!}
    {
    \begin{tabular}{lcc}
    \toprule
    Method & Audio-Centric & Overall \\
    \midrule
    MISA        & 80.0 $\pm$ 6.8 & 61.6 $\pm$ 5.4 \\
    MISA + CATI & 77.4 $\pm$ 6.9 & 60.7 $\pm$ 4.8 \\
    \bottomrule
    \end{tabular}
    }
\end{wraptable}

\subsection{Evaluation on R2-AVSBench}
\label{ref:r2avs}
 
R2-AVSBench~\citep{zhou_think_2025} rephrases references by replacing the acoustic attribute with world knowledge, so that ``The first object to make a sound'' becomes ``The electrically powered object used to expedite moisture evaporation from hair''. Resolving such a reference requires functional and visual reasoning rather than acoustic discrimination, which is not what CATI intervenes on, and CATI gives no gain there (Table~\ref{tab:r2avs}). We report it for completeness and distinguish it from the rephrased split of Table~\ref{tab:rephrased_exp}, whose purpose is to vary the surface form of the same acoustic attribute.

\subsection{Limitations and Future Work}
\label{ref:limitation}
Despite these gains, our analysis identifies a significant \textbf{limitation and bottleneck} stemming from the precision of current audio separation frameworks. Ablation studies on source decomposition show that general-purpose models often struggle with the high-density acoustic overlap inherent in Ref-AVS scenes, directly capping the quality of the counterfactual mixtures. While utilizing high-fidelity models like ht-demucs provides a temporary advantage in musical scenes, the difficulty of cleanly separating multi-instrument or non-musical sources remains a primary obstacle. These findings serve as a strong motivation for the community to develop more robust, category-agnostic separation models that can handle complex, real-world acoustic environments, which would further unlock the potential of counterfactual interventional training in multimodal tasks.

\paragraph{Scope of the Intervention.}
A second limitation concerns the scenes CATI can act on. Constructing a counterfactual pair requires at least two objects sounding at the same time: the target of an expression such as ``the loudest sounding object'' can be changed only by re-ordering sources that are
simultaneously audible. Table~\ref{tab:unseen} applies the C-Ref-AVSBench categorization to the Unseen subset of Ref-AVSBench, whose $13$ categories are disjoint from the training categories.
 
\begin{table}[h]
\centering
\caption{Modality split of the Unseen subset ($\mathcal{J}\&\mathcal{F}$). $\pm$ is a $95\%$ video-clustered bootstrap interval.}
\label{tab:unseen}
\begin{tabular}{l|cccc}
\toprule
Method & Audio-Centric & AV-Grounded & Visual-Centric & Overall \\
\midrule
Sa2VA-1B~\citep{yuan_sa2va_2025} & $85.7 \pm 3.0$ & $83.8 \pm 4.0$ & $84.9 \pm 4.2$ & $85.1 \pm 2.4$ \\
MISA                          & $84.9 \pm 3.0$ & $86.3 \pm 3.3$ & $84.5 \pm 4.2$ & $85.1 \pm 2.2$ \\
MISA + CATI                   & $85.7 \pm 3.3$ & $85.9 \pm 3.6$ & $83.5 \pm 4.3$ & $85.2 \pm 2.6$ \\
\bottomrule
\end{tabular}
\end{table}

CATI gives no measurable gain in any Unseen subset. The Unseen categories differ from the training distribution and contain fewer of the multi-source scenes CATI intervenes on: 63.7\% of Seen videos have at least two simultaneously sounding annotated objects, against 19.7\% of Unseen videos, and a scene with a single continuous source admits no counterfactual pair at all, so the intervention has little to act on. This is the same pattern as the category-wise results in Table~\ref{tab:abs_category}. Extending counterfactual intervention to such scenes would require a different construction, for example one that manipulates onset timing across shots rather than relative attributes within a mixture.

\paragraph{Scope of the rejection mechanism.}
Rejection is supervised only on Null samples, which Ref-AVSBench constructs from
audio-dependent expressions in silent scenes, so the learned rule is keyed to acoustic
absence rather than to whether the expression requires audio. Under silent input the model therefore also rejects every Visual-Centric and AV-Grounded query, where the target should still be segmented, and under off-scene audio it rejects nothing. Conditioning rejection jointly on acoustic absence and query type, by augmenting the training data with silent-audio Visual-Centric samples that retain their mask supervision ($a(d) = 1$), is the direct remedy, and we leave it to future work.

\end{document}